\documentclass{article}
\usepackage{PRIMEarxiv}
\usepackage[utf8]{inputenc}
\usepackage[T1]{fontenc}
\DeclareUnicodeCharacter{2011}{\mbox{-}}
\usepackage{graphicx}
\usepackage{booktabs}
\usepackage{multirow}
\usepackage{amsmath,amssymb,amsfonts,amsthm}
\usepackage{mathrsfs}
\usepackage[table]{xcolor}
\usepackage{textcomp}
\usepackage{algorithm}
\usepackage{algpseudocode}
\usepackage{longtable}
\usepackage{rotating}
\usepackage{array}
\usepackage{tabularx}
\usepackage{adjustbox}
\usepackage{float}
\usepackage{pifont}
\usepackage{placeins}
\usepackage{microtype}
\usepackage{url}
\usepackage{hyperref}
\hypersetup{hidelinks}
\title{ConvSeqBoost: A CNN-LSTM--AdaBoost Framework for Binary Respiratory Diagnosis-Label Prediction and Shortcut Auditing on ICBHI 2017}
\author{
Jatin Gupta$^{1}$, Santosh Kumar$^{2}$, Ali Imam Abidi$^{3}$ \\
$^{1}$Indian Institute of Technology Kharagpur (IIT Kharagpur), Kharagpur, West Bengal, India \\
$^{2}$International Institute of Information Technology Naya Raipur (IIIT-NR), Naya Raipur, Chhattisgarh, India \\
$^{3}$Sharda University, Greater Noida, Uttar Pradesh, India \\
Corresponding author: \texttt{jatingupta261001@gmail.com} \\
\texttt{santosh@iiitnr.edu.in}; \texttt{aliabidi4685@gmail.com}
}
\begin{document}
\maketitle
\begin{abstract}
High performance on respiratory sound benchmarks may reflect demographic and recording-device patterns rather than clinically useful acoustic discrimination. We present and retrospectively audit Convolutional Sequential Boosting (ConvSeqBoost), a two-stage framework for binary diagnosis-label prediction on ICBHI 2017. A compact CNN-LSTM processes log-Mel spectrograms, and an AdaBoost meta-classifier combines its unhealthy-class probability with patient and recording metadata. We compare this framework with acoustic-only and metadata-only models and simple demographic rules. The evaluation includes 6,898 respiratory cycles from 126 patients, with 78 training and 48 test patients in a modified patient-disjoint partition. Whole-dataset preprocessing choices limit interpretation as a fully isolated assessment of generalization.

The full model, metadata-only model and age rule each achieve 96.92\% pooled-cycle binary balanced accuracy; the full-model patient-clustered 95\% confidence interval is 93.8--99.1\%. Patient-level balanced accuracy is 89.71\%, with 27 of 34 diseased patients and all 14 healthy patients classified correctly. All seven diseased children younger than five with upper respiratory tract infection or bronchiolitis are missed. In a single-device pediatric subset of 21 patients, the CNN-LSTM acoustic probability yields an AUC of 0.531 across cycles and 0.469 after patient-level aggregation. Held-out-device sensitivity is 46.9--50.6\%, with no healthy cases available to estimate specificity.

These findings show how high pooled-cycle performance can coexist with subgroup failures. The evaluated acoustic fusion does not improve the reported balanced accuracy over metadata alone, supporting the use of simple-rule baselines and patient-level reporting when interpreting this diagnosis-label task.
\end{abstract}
\section{Introduction}
Respiration is a fundamental aspect of human life.
It is essential for maintaining physiological homeostasis and is controlled by the human brain, particularly the brain stem~\cite{Homma2008}. Pulmonary diseases, including Chronic Obstructive Pulmonary Disease (COPD), pneumonia, and lung tumors, among others, are the 3\textsuperscript{rd} leading cause of mortality globally~\cite{Wang2018}. Key contributing factors include air pollution, tobacco use, and occupational exposure~\cite{Salvi2018}, which significantly increase the burden of respiratory diseases, particularly in low-resource settings. In 2021, a total of $468.3$ million individuals worldwide were diagnosed with Chronic Respiratory Diseases (CRDs), with an age-standardized occurrence rate of $5785.40$ per one million population~\cite{Wang2018}. During the COVID-19 pandemic, additional CRDs casualties were documented, with an enumerated number of $4.4$ million deaths and $108.50$ million disability adjusted life years (DALYs) worldwide, respectively~\cite{Cao2025}.

Although global statistics on CRDs are concerning, the burden is disproportionately borne by global populations in low-resource settings such as tribal communities and remote regions, where medical facilities are scarce~\cite{kumar2024novel}. In India, the increasing prevalence of CRDs affected the overall burden of the disease throughout the country, particularly in low epidemiological transition level (ETL) states where the availability of medical facilities and services is scarce~\cite{Salvi2018}. The scarcity of these medical resources and facilities underscores the urgent need for targeted, rapid and affordable methods for the real-time monitoring of patients with CRDs using intelligent techniques \cite{10690252,10473755}.

Traditional CRDs diagnostic methods, such as auscultation, are subjective and can delay the early detection of respiratory diseases\cite{kumar2024novel}. Artificial Intelligence (AI)-driven diagnostics open the door to leveraging intelligent approaches to achieve faster, more consistent detection of respiratory diseases~\cite{Kim2021}.
Medical diagnostics-based imaging methods (e.g., chest-X rays and Computed Tomography (CT) scans, together with Pulmonary Function Test (PFT)/spirometry and standardized questionnaires such as the COPD Assessment Test (CAT) and the Modified Medical Research Council Dyspnea Scale (mMRC), serve as essential instruments for early detection and precise prognosis of COPD, in accordance with the Global Initiative for Chronic Obstructive Lung Disease (GOLD) protocols.
Although the availability of portable and handheld spirometer devices played a vital role in improving accessibility to early respiratory diseases, these spirometry testing methods and enabled devices still need proper techniques and professional assistance to ensure patient cooperation with expert medical staff for accurate COPD results. However, medical imaging approaches have limitations such as high costs, a limited supply of medical diagnosis devices, and the inability to provide ongoing health surveillance of COPD findings.
GOLD guidelines have depicted the measurement of the severity of respiratory disease in different categories (that is, mild, moderate, severe, and very severe). The classification approach for respiratory disorders assesses the degree of airflow restriction and recommends treatment choices based on indications and aggravation risk. The GOLD standard provides a well-defined and unified diagnostic system and method for the early detection, diagnosis, treatment, and management of respiratory diseases around the world~\cite{kumar2024novel,CHEN2025128694}.

Classical Machine Learning (ML) methods are built on carefully engineered lung sound features that provide meaningful and practical contributions to respiratory disease classification~\cite{Xu2024}. However, analysis of overlapped symptoms (that is, asthma and COPD) of respiratory diseases is cumbersome due to the high correlation within classes and between classes of lung auscultation samples, which leads to a high rate of misclassifications and biased prediction accuracy for early detection of respiratory diseases. Moreover, training models on large datasets of annotated respiratory samples (such as chest X-rays, CT scans, etc.) is time-consuming, hindering rapid detection.

To solve these issues, Deep Learning (DL) techniques are gaining tremendous popularity due to their future prospects for early detection of respiratory diseases. DL approaches have been effective in automated respiratory sound analysis, where lung sounds were utilized to predict wheezes and crackles, which are common indicators of COPD, asthma, Upper Respiratory Tract Infection (URTI), Lower Respiratory Tract Infection (LTRI), and pneumonia~\cite{Pessoa2023}.
Despite developments, such models continue to face obstacles in accurately predicting and classifying a healthy or non-healthy lung sound~\cite{Kim2021}. Other issues, including data imbalance and challenges with generalization, persist, leading to subpar performance of these models~\cite{Park2023}.

\subsection{Motivation and Contributions}
Conventional diagnostic approaches, such as pulmonary function testing (PFT), spirometry, and stethoscope-based auscultation, are subjective and frequently diagnose chronic respiratory disorders at a later stage. ML and DL approaches have shown promise, but current studies face critical challenges: (1) limited and imbalanced respiratory datasets, (2) variations in recording equipment, samples, and patient demographics, and (3) significant variation of samples within class and between classes, prone to noise sensitivity and poor generalization across domains~\cite{Garcia-Mendez2023}. Furthermore, computational cost and overfitting issues continue, particularly in small-scale data and high-capacity networks~\cite{Sabry2024}.

We investigate whether acoustic predictions improve binary patient diagnosis-label classification beyond demographic and recording metadata, and whether pooled-cycle performance obscures patient-level and pediatric subgroup failures.
To address this question, we audit a two-stage multi-modal DL framework for the classification of healthy versus diseased patients from respiratory auscultation cycles, and we evaluate it under a patient-disjoint evaluation protocol. The proposed framework employs a fusion of DL models to extract features from lung sound signal datasets. The proposed framework employs a Convolutional Neural Network (CNN) to extract spatial features from lung sound signals for respiratory diseases classifications. To measure the correlation of lung sound signals, the proposed framework extracts transient, spatial, and frequency-time features using a customized Long Short-Term Memory (LSTM) model to discriminate non-stationary characteristics of lung sound signals for automated detection, thereby capturing variations in lung auscultation due to wheezing and crackling in respiratory diseases. By capturing discriminatory non-stationary and non-linear characteristics  of lung sound signals, including time-dependent varying components, mean, and power spectral density, and other statistical properties, the framework is intended to support the screening of lung diseases; whether the acoustic stage contributes beyond patient metadata is examined explicitly in Section~\ref{sec:experimental_results}.
Disease severity, progression, and early clinical onset are not evaluated because such annotations are absent from ICBHI, and embedded-device benchmarking is left to future work (Section~\ref{sec:conclusion}).

Furthermore, the proposed framework employs a customized ensemble AdaBoost technique to classify respiratory abnormalities across recorded cases. The proposed framework recapitulates the extracted features from lung sound signals by demonstrating strong potential for capturing both spectral features and temporal features in respiratory sounds for statistical analysis of lung abnormalities. The framework combines spatial-temporal patterns from lung sound spectrograms with contextual information from patient metadata, and the contribution of each information source is assessed with ablations, rule baselines, a restricted pediatric subset and leave-one-device-out testing. The main contributions of this paper are outlined below:

\begin{enumerate}
    \item \textbf{Two-stage multimodal framework:}
    We implement ConvSeqBoost, which combines a CNN-LSTM acoustic module (154,914 trainable parameters) with an AdaBoost meta-classifier using patient-grouped out-of-fold acoustic probabilities and structured metadata. This provides a common framework for evaluating the contribution of acoustic, demographic and recording features.

    \item \textbf{Comparison with simple baselines:}
    We compare acoustic, metadata-only and fused models with age- and device-based rules for binary ICBHI diagnosis-label prediction.

    \item \textbf{Evaluation-unit analysis:}
    We distinguish pooled-cycle performance from patient-level predictions and show how the evaluation unit changes the interpretation of model performance.

    \item \textbf{Pediatric failure analysis:}
    We identify errors concentrated in seven diseased children younger than five and examine performance within a single-device pediatric subset.

    \item \textbf{Assessment of architectural and device effects:}
    We report existing architectural ablations and held-out-device sensitivity results, without claiming hybrid-model superiority or clinical deployment readiness.
\end{enumerate}

The proposed `Convolutional Sequential Boosting' (ConvSeqBoost) framework is therefore reported as a transparent baseline together with the analyses needed to interpret it, and it provides a reference for interpreting binary diagnosis-label results on ICBHI.

The remainder of this paper is organized as follows. First, Section~\ref{sec:related_work} reviews prior research and other benchmark approaches/models in the domain of automated respiratory anomaly detection. Section~\ref{sec:dataset} details the dataset, how the log-Mel spectrogram is generated along with the patient and hardware metadata preprocessing pipeline. Section~\ref{sec:model} provides the architectural representation of the presented two-stage ConvSeqBoost framework, including the CNN-LSTM module and the AdaBoost module. Section~\ref{sec:experimental_results} lays out the experimental configuration, evaluation metrics, as well as the empirical performance across different sampling strategies and feature sets. Section~\ref{sec:final_results} provides a comprehensive discussion along with an ablation on model optimization, and a protocol comparison with prior ICBHI studies. Finally, Section~\ref{sec:conclusion} concludes the study and points our possible future research directions. Sections~\ref{sec:dataset} and~\ref{sec:experimental_results} additionally contain the label definition, the patient-disjoint partition, the ablations, the restricted pediatric analysis and the leave-one-device-out evaluation.

\section{Related Works}
\label{sec:related_work}
Recent studies on respiratory sound classification have primarily employed classical ML techniques, which use publicly available datasets ICBHI and King Abdulaziz University Hospital (KAUH) and other datasets for their research \cite{10690252}.
\cite{10690252} and \cite{10473755} used handcrafted features together with interpretable models to diagnose respiratory diseases but they have shifted towards deep learning and hybrid methods because these techniques provide better results and greater system capacity.
A comprehensive summary of key studies on respiratory sound classification using the ICBHI dataset, categorized by year, architecture, input features, and methodological innovations, is presented in Table~\ref{tab:rw_summary}.

\begin{longtable}{p{0.8cm} p{0.6cm} p{2.4cm} p{2.5cm} p{1.0cm} p{3cm}}

\caption{Summary of key studies using the ICBHI dataset for respiratory sound classification, organized by year and architecture.}
\label{tab:rw_summary}\\

\toprule
\textbf{Year} & \textbf{Study} & \textbf{Architecture} & \textbf{Input Features} & \textbf{Dataset Split} & \textbf{Key Innovation} \\
\midrule
\endfirsthead

\multicolumn{6}{c}{\textbf{Table \thetable{} (continued)}}\\
\toprule
\textbf{Year} & \textbf{Study} & \textbf{Architecture} & \textbf{Input Features} & \textbf{Dataset Split} & \textbf{Key Innovation} \\
\midrule
\endhead

\midrule
\multicolumn{6}{r}{\textit{Continued on next page}}\\
\endfoot

\bottomrule
\endlastfoot

2018 & \cite{Chambres2018} & Boosted Tree (Classical ML) & LPCC, hand-crafted & 60:40 & Traditional feature-engineered ML pipeline \\
2019 & \cite{Kok2019} & Ensemble CNN & Gamatone, Cochleogram & 80:20 & Auditory-inspired TF representations \\
2019 & \cite{Perna2019} & LSTM (RNN) & Auscultation signals & 80:20 & Temporal modeling using LSTM \\
2020 & \cite{Pham2020} & C-RNN, Convolutional Neural Network-Mixture of Experts (CNN-MoE) & Spectrogram & 5-Fold CV & Hybrid ensemble with recurrent and MoE modeling \\
2020 & \cite{Nguyen2020} & CNN, SE-8Cycle & Log-Mel + DA & 80:20 & Snapshot ensembles and cyclical learning rates \\
2021 & \cite{Pham2021} & CNN-MoE & Spectrogram & 5-Fold CV & MoE for multi-condition classification \\
2021 & \cite{Mukherjee2021} & ResNet-Attention & STFT + Q-wavelet & 5-Fold CV & Attention mechanism on hybrid TF inputs \\
2021 & \cite{Gairola2021} & CNN + FT + CBA & Log-Mel & 80:20 & RespireNet: data/device robust CNN pipeline \\
2022 & \cite{Nguyen2022} & ResNet50/101 & Spectrum-corrected Mel & 60:40 & Co-Tuning, StochNorm, and Transfer Learning \\
2022 & \cite{Brunese2022} & Neural Net + K-Nearest Neighbors (KNN)/ Support Vector Machine (SVM)/ etc. & Mel-Frequency Cepstral Coefficients (MFCC), Chromagram, RMS, etc. & Stratified 10-Fold CV & Classifier ensemble on rich audio features \\
2023 & \cite{c-dnn} & Lightweight Deep Neural Network (DNN) & Spectrograms & 60:40 \& 80:20 & Feature fool exploitation technique for robust and lightweight anomaly detection \\
2023 & \cite{10382751} & AusculuNET (Ensemble CNN) & Log-Mel Spectrogram & Official Splits & Snapshot ensemble of CNNs utilizing a cosine cycle learning rate schedule \\
2024 & \cite{Bae2024} & AST with PatchMix (Transformer) & Log-Mel with PatchMix & 60:40 & Contrastive learning with Patch-Mix augmentation \\
2025 & \cite{10904160} & CNN with ML-TCN (Temporal Convolutional Network) & Spectrograms & Official Splits & Multi-level TCNs to capture spatiotemporal correlations with transfer learning \\
2025 & \cite{Chu2025} & CycleGuardian (Hybrid) & Hybrid Spectrograms & 60:40 & Deep clustering + lightweight model design \\
\end{longtable}
\vspace{2mm}
\noindent
\parbox{\textwidth}{
\tiny
\textit{Abbreviations:}
ML: Machine Learning, CNN: Convolutional Neural Network, LPCC: Linear Predictive Cepstral Coefficients, TF: Time-Frequency, LSTM: Long Short-Term Memory, RNN: Recurrent Neural Network, CNN-MoE: Convolutional Neural Network-Mixture of Experts, MoE: Mixture of Experts, DA: Data Augmentation, SE-8Cycle: Squeeze-and-Excitation Eight-Cycle Network, STFT: Short-Time Fourier Transform, FT: Fourier Transform, CBA: Class-Balanced Augmentation, KNN: K-Nearest Neighbors, SVM: Support Vector Machine, MFCC: Mel-Frequency Cepstral Coefficients, RMS: Root Mean Square, DNN: Deep Neural Network, AST: Audio Spectrogram Transformer, TCN: Temporal Convolutional Network, ML-TCN: Multi-Level Temporal Convolutional Network, CV: Cross-Validation.
}

\subsection{Classical ML Approaches}
Fundamental machine learning methods that require precise feature development, continue to provide essential information and workable solutions for respiratory sound classification. These systems operates through two distinct steps which start with the extraction of specific audio features from the original audio stream and end with the implementation of a classification system to identify patterns~\cite{Xu2024,10690252}.
ML improves algorithmic predictive accuracy by learning discriminatory features and patterns from data. Ensemble and Neural Network (NN)-based models, with their multi-layered neural networks, handle complex data structures, making them computationally powerful tools for managing non-linear and intricate datasets in respiratory diseases.
\cite{Brunese2022} developed a dual-stage supervised ML approach for respiratory sound analysis and lung disease detection. They developed a comprehensive set of numerical features from breath audio, including Chromagram, Root Mean Square, Bandwidth, Spectral Roll-Off, etc. The method achieved high F-Measures on real-world datasets, demonstrating its potential for non-invasive and rapid screening.
\cite{Chambres2018} used a boosted decision-tree classifier for respiratory sound events and aggregated cycle predictions at the patient level. The published patient confusion matrix yields a binary balanced accuracy of 84.95\% (sensitivity 85.29\%, specificity 84.62\%) on the 60:40 split. The authors note the limited number of evaluated patients.
A study by \cite{Kok2019} proposed a bio-inspired CNN model using cochleograms-time-frequency representations inspired by the human cochlea - to improve robustness against acoustic noise in respiratory disease detection. They achieved 85.10\% accuracy for wheeze and 73.80\% for crackle detection, highlighting the effectiveness of auditory-driven features in respiratory sound classification. The major shortcomings of the proposed model are that it suffers from high noise in the wheezing sample, leading to greater overlap between respiratory diseases.

\subsection{Deep Learning Based Approaches}
Deep learning has changed how deep learning systems classify pulmonary sounds because these systems can now automatically learn from audio files to achieve their highest performance level. The advancements cover multiple architectural options which include Convolutional Neural Networks (CNNs) and Recurrent Neural Networks (RNNs) and the newest Transformer-based systems that combine their architectural design with advanced training methods and data processing techniques.

\subsubsection{CNN-Based Approaches}

Convolutional Neural Networks (CNNs) have been a fundamental technology for deep learning audio processing because they enable analysis of audio data through visual spectrogram representations. The system detects patterns in respiratory sounds because it uses hierarchical feature learning which is its main strength.
The RespireNet, developed as a CNN model for situations with low available data to solve equipment recording discrepancies and data limitations through its three core functions of device-specific fine-tuning and data augmentation and input optimization methods~\cite{Gairola2021}.
Developers created a snapshot ensemble method to classify lung sounds which lets users extract high-level features from log-Mel spectrograms by collecting various local optimal models that were trained with a cosine learning rate technique during one training period~\cite{Nguyen2020}.
A research study conducted by \cite{Pham2021} used a CNN-MoE (Mixture of Experts) system for respiratory sound and disease classification. Its two-class sound-event score was 84.4\% under five-fold random cross-validation; the authors also reported results using the official ICBHI split.

\subsubsection{RNN and Transformer Architectures}
Alternative deep learning architectures beyond CNNs have also been explored to represent different aspects of respiratory sound data, particularly its temporal characteristics.
Recognizing the temporal complexity of respiratory sounds, \cite{Perna2019} introduced an RNN-based framework for anomaly and disease classification using auscultation signals. Their model, trained with an 80:20 train-test split, leveraged LSTM architectures to capture long-term acoustic dependencies and showed strong performance on sequential tasks. However, it achieved an ICBHI score of 74\%, suggesting limited generalization despite accounting for temporal features, and highlighting the ongoing need for enhanced modeling strategies in respiratory anomaly detection.
\cite{Bae2024} developed a Patch-Mix Contrastive Learning (PCL) framework for respiratory sound classification, using a pre-trained Audio Spectrogram Transformer (AST). The AST model employs 128-dimensional log Mel filterbank characteristics to convert audio into an image-like representation compatible with Transformer topologies. Their innovative Patch-Mix augmentation combines spectrogram patches from different instances, and the contrastive learning technique uses these mixed embeddings as positive pairs in latent space. Compared to previous benchmarks on the ICBHI dataset, this technique improved performance over models trained with traditional loss functions in addressing hierarchical label structures by 4.08\%. The application of AST highlights the growing importance of transfer learning from large-scale audio and vision models in medical applications.

\subsubsection{Advanced Techniques and Frameworks}
Beyond specific architectural choices, researchers are increasingly integrating advanced learning techniques and comprehensive frameworks to enhance model performance, robustness, and deployability.
Nguyen and Pernkopf incorporated pre-trained ResNet models for lung sound and pulmonary disease classification. They combined co-tuning, vanilla fine-tuning \& stochastic normalization to overcome data scarcity and variability. They also introduced spectrum correction to accommodate for device variances. Their systems consistently outperformed existing ones, demonstrating a comprehensive transfer learning strategy and addressing challenges in clinical AI~\cite{Nguyen2022}.
CycleGuardian, a lightweight network for autonomous respiratory sound classification, was proposed by \cite{Chu2025}. The system addresses challenges like data scarcity, noise, and large model sizes by using hybrid spectrograms, deep clustering, and multi-objective optimization.

\subsection{Shortcut Learning, Device Effects and Evaluation Protocols}

Reported performance on small clinical audio datasets depends strongly on how the data are partitioned and on what is correlated with the label. Cycles from the same patient are highly correlated, so partitions must be patient-disjoint and uncertainty should be estimated by resampling patients rather than cycles. In ICBHI, the diagnosis, the patient's age and the recording stethoscope are strongly entangled (Section~\ref{sec:dataset}), and recording equipment is a known source of domain shift that device-specific fine-tuning~\cite{Gairola2021} and spectrum correction~\cite{Nguyen2022} attempt to mitigate. Held-out centres or domains are the strongest tests of fused metadata and domain information; our evaluation approximates them by combining a patient-disjoint partition, a restricted pediatric subset and leave-one-device-out testing on a fixed, small public dataset in which these controls are only partly possible.

Prior work has already combined respiratory sounds with metadata in BTS~\cite{auditKim2024BTS}, documented ICBHI age and recording-device confounding, including the exclusive use of Meditron for healthy recordings, in the DeepBreath supplementary analysis~\cite{auditHeitmann2023DeepBreath}, and identified patients 156 and 218 in both official partitions~\cite{auditJacobs2025LungSound}. Building on those findings, this audit quantifies how a simple age rule matches the fused model for the binary diagnosis-label endpoint and how patient-level reporting exposes seven missed pediatric cases. These results provide an interpretation of this evaluation; they do not establish a new architecture or the first identification of ICBHI confounding.

\section{Data Preprocessing and Feature Extraction}
\label{sec:dataset}
\begin{figure}
    \centering
    \includegraphics[width=\textwidth]{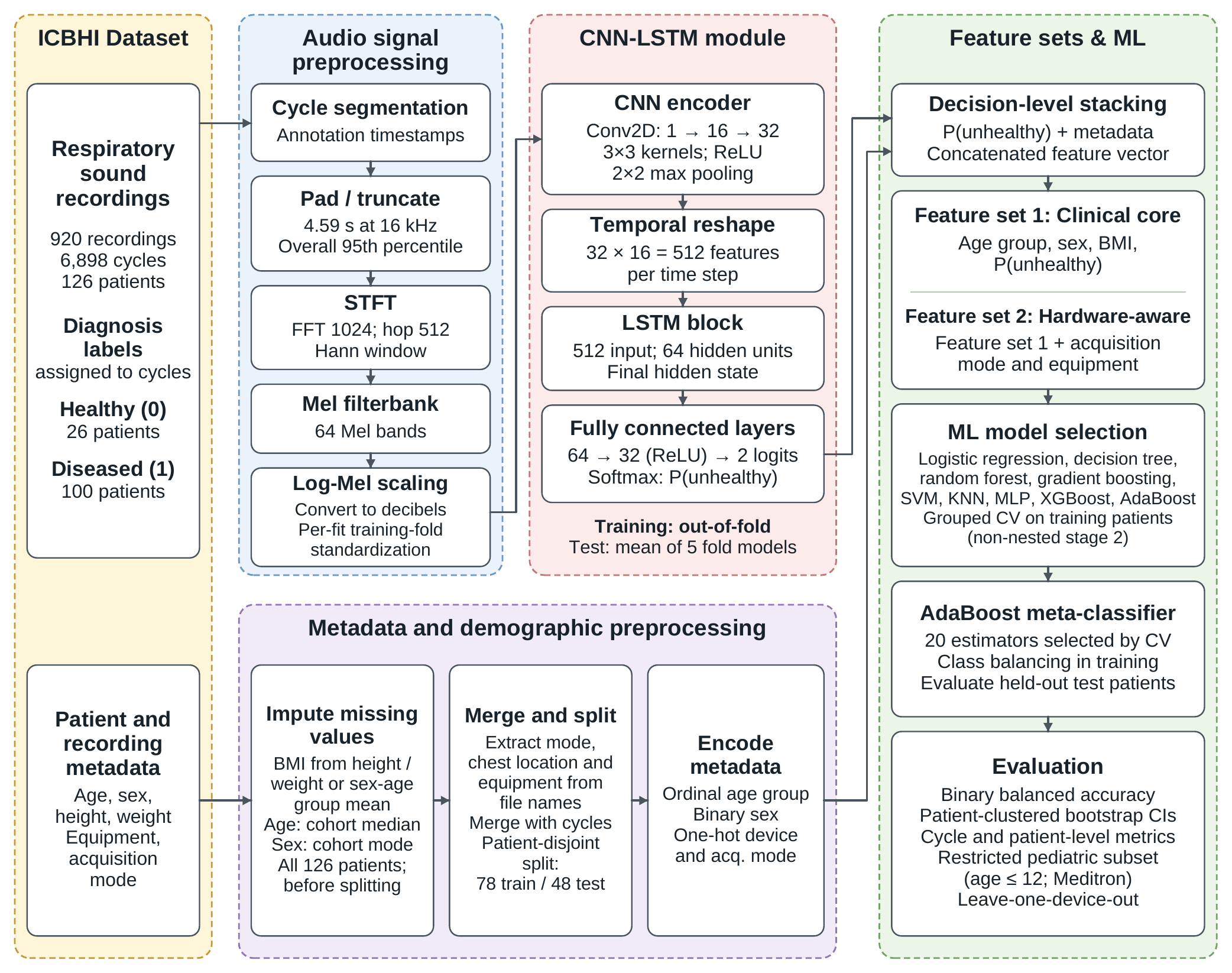}
    \caption{Overview of the proposed ConvSeqBoost framework combining CNN-LSTM and AdaBoost modules.}
    \label{fig:method_pipeline}
\end{figure}

This section outlines the critical data preparation and feature engineering pipeline, which forms the foundation of our diagnostic framework. We begin by introducing the ICBHI 2017 dataset and then provide a detailed description of our preprocessing techniques for both the raw audio recordings and the associated patient metadata. This process culminates in the generation of log-Mel spectrograms, which serve as the primary input features for our model. The relationship between these preparatory stages and the complete ConvSeqBoost framework is illustrated in the overall framework architecture shown in Figure~\ref{fig:method_pipeline}.

\subsection{Dataset description}
We utilized the {ICBHI 2017 Respiratory Sound Database}\footnote{\url{https://bhichallenge.med.auth.gr/ICBHI_2017_Challenge}} to classify patients as healthy or diseased from respiratory sounds (COPD, asthma and other respiratory conditions), which contains $5.5$ hours of recordings of $126$ patients, collected using multiple acquisition modes and from different respiratory body locations. The ICBHI dataset consists of corresponding patient demographic information (i.e., sex, height, weight, age \& body mass index (BMI)), respiratory cycle-level annotations (i.e., wheezes and crackles), diagnostic labels, and an official train-test split ratio of $60:40$~\cite{ICBHI}. After segmentation the database contains 6,898 respiratory cycles from 920 recordings; 26 patients (322 cycles) are healthy and 100 patients (6,576 cycles) have a diagnosed disease.

\subsubsection{Label Definition and Dataset Confounding}
\label{sec:label_confound}

The binary label used throughout this work is the \emph{diagnosis of the patient}, assigned to every respiratory cycle of that patient (healthy = 0, any disease = 1); it is not derived from the cycle-level crackle/wheeze annotation. Table~\ref{tab:label_vs_annotation} shows that 50.8\% of the cycles of diseased patients contain neither a crackle nor a wheeze, and that 94.1\% of the cycles of healthy patients contain none; the task is therefore patient-diagnosis classification from auscultation cycles rather than detection of adventitious sounds in each cycle.

\begin{table}[htb]

\centering
\scriptsize
\caption{Cycle label (patient diagnosis) versus cycle-level adventitious-sound annotation (number of cycles, all 6,898 cycles).}
\label{tab:label_vs_annotation}
\begin{tabular}{lccccc}
\toprule
\textbf{Patient label} & \textbf{Crackle} & \textbf{Crackle+wheeze} & \textbf{Wheeze} & \textbf{None} & \textbf{\% none} \\
\midrule
healthy (patient) & 16 & 1 & 2 & 303 & 94.1 \\
unhealthy (patient) & 1848 & 505 & 884 & 3339 & 50.8 \\
\bottomrule
\end{tabular}
\end{table}

\begin{figure}[htb]
    \centering
    {\includegraphics[width=0.95\linewidth]{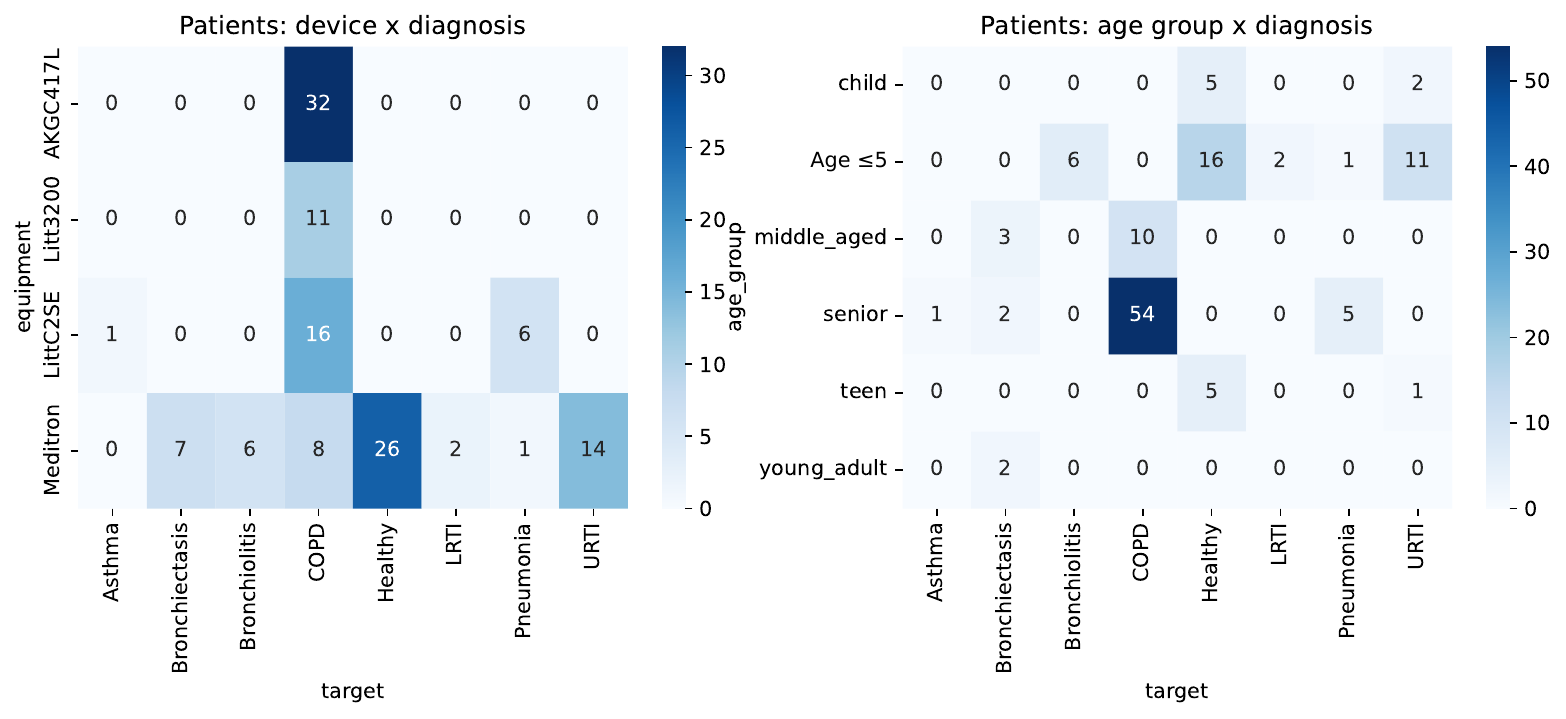}}
    \caption{Number of patients per recording device and diagnosis (left) and per age group and diagnosis (right). Healthy patients occur only in the young age groups and with the Meditron stethoscope.}
    \label{fig:confounding}
\end{figure}

The dataset is also strongly confounded. Table~\ref{tab:dev_diag} and Table~\ref{tab:age_diag} show that all 26 healthy patients are children aged five or younger (16), children older than five and aged 12 or younger (5) or teenagers (5) recorded with the Meditron stethoscope, whereas every patient aged 18 years or older is diseased. The AKGC417L and Litt3200 stethoscopes contain only COPD patients, LittC2SE contains asthma, COPD and pneumonia patients, and the diseased children (URTI, bronchiolitis, LRTI, pneumonia) are likewise recorded with Meditron. Consequently, age and recording device are almost perfectly predictive of the label (Figure~\ref{fig:confounding}), a fact that governs the interpretation of every result in Section~\ref{sec:experimental_results}.

\begin{table*}[htb]

\centering
\scriptsize
\caption{Number of patients per recording device and diagnosis (a patient recorded with several devices is counted for each).}
\label{tab:dev_diag}
\resizebox{\textwidth}{!}{
\begin{tabular}{lcccccccc}
\toprule
\textbf{Device} & \textbf{Asthma} & \textbf{Bronchiectasis} & \textbf{Bronchiolitis} & \textbf{COPD} & \textbf{Healthy} & \textbf{LRTI} & \textbf{Pneumonia} & \textbf{URTI} \\
\midrule
AKGC417L & 0 & 0 & 0 & 32 & 0 & 0 & 0 & 0 \\
Litt3200 & 0 & 0 & 0 & 11 & 0 & 0 & 0 & 0 \\
LittC2SE & 1 & 0 & 0 & 16 & 0 & 0 & 6 & 0 \\
Meditron & 0 & 7 & 6 & 8 & 26 & 2 & 1 & 14 \\
\bottomrule
\end{tabular}
}
\end{table*}

\begin{table*}[htb]

\centering
\scriptsize
\caption{Number of patients per age group and diagnosis.}
\label{tab:age_diag}
\resizebox{\textwidth}{!}{
\begin{tabular}{lcccccccc}
\toprule
\textbf{Age group} & \textbf{Asthma} & \textbf{Bronchiectasis} & \textbf{Bronchiolitis} & \textbf{COPD} & \textbf{Healthy} & \textbf{LRTI} & \textbf{Pneumonia} & \textbf{URTI} \\
\midrule
child & 0 & 0 & 0 & 0 & 5 & 0 & 0 & 2 \\
age $\leq 5$ & 0 & 0 & 6 & 0 & 16 & 2 & 1 & 11 \\
middle\_aged & 0 & 3 & 0 & 10 & 0 & 0 & 0 & 0 \\
senior & 1 & 2 & 0 & 54 & 0 & 0 & 5 & 0 \\
teen & 0 & 0 & 0 & 0 & 5 & 0 & 0 & 1 \\
young\_adult & 0 & 2 & 0 & 0 & 0 & 0 & 0 & 0 \\
\bottomrule
\end{tabular}
}
\end{table*}

\subsection{Lung Sound Preprocessing - Segmentation and Standardization}

Each continuous lung recording was first segmented into individual respiratory cycles using the start and end timestamps [t] provided in the dataset's annotations.  The pre-processed lung sounds were divided into distinct segments by following the pre-processing steps:
\begin{itemize}
    \item \textbf{Cycle Padding:}
         Cycle padding is the process of adjusting the length of each segmented respiratory cycle to a standardized duration. To keep inputs for the model uniform with standardized durations, we analyzed annotations of segments of the ICBHI dataset. The analysis of the overall cycle-duration distribution, including cycles later assigned to the test partition, found a mean respiratory cycle of $2.70$ seconds and a 95th percentile of $4.59$ seconds. Now, to avoid losing the late-stage transient events (crackles/wheezes), while still having uniform input dimensions, we used a fixed padding and truncation window of 4.59 seconds, successfully preserving the complete acoustic profile intact for approximately 94.9\% of the dataset.

         \begin{figure}
             \centering
             \includegraphics[width=\linewidth]{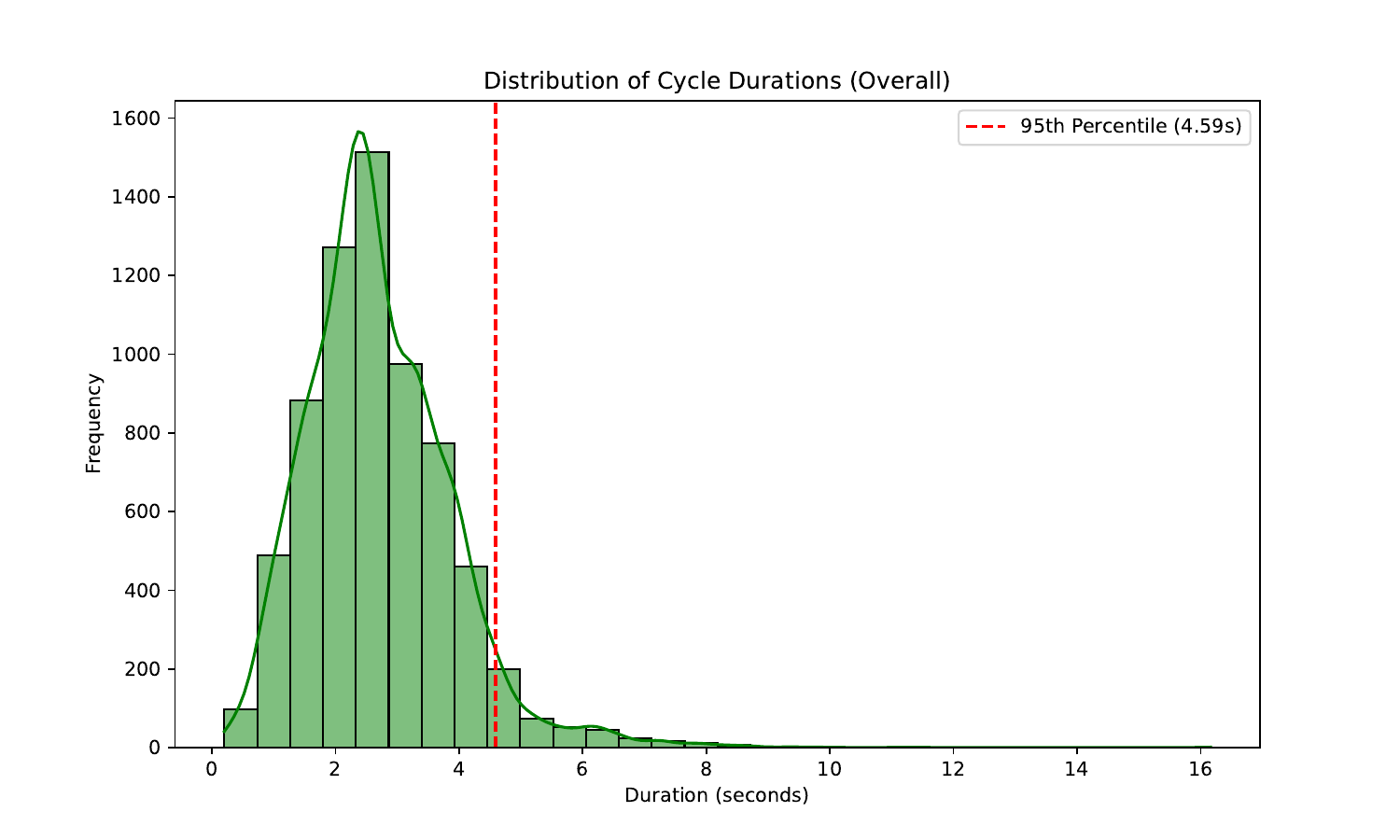}
             \caption{Distribution of Cycle Durations of Segments (all 6,898 cycles)}
             \label{fig:placeholder}
         \end{figure}

    \item \textbf{Sampling Rate:}
        A sampling rate is defined as the number of times per second that a continuous, real-world signal (such as an audio wave) is measured and transformed into a digital data point. It is measured in hertz (Hz) or kilohertz (kHz). A higher sampling rate captures more detail from the original sound wave, resulting in higher-fidelity audio. For this study, a sampling rate of 16 kHz (16,000 samples per second) was used. This rate is standard for speech and respiratory sound analysis because it can accurately capture all frequencies up to 8 kHz, which is well above the range of diagnostically important lung sounds like wheezes and crackles.
\end{itemize}

\subsection{Meta and Demographic Data Preprocessing}
In addition to audio features, two primary types of metadata were preprocessed and integrated: patient-level demographic data and recording-specific metadata. The demographic data, including age, sex, and Body Mass Index (BMI), offer insights into the physiological characteristics of the patient, which often correlate with respiratory health. The recording-specific metadata, such as the acquisition mode and equipment type, helps account for technical variability in the data collection process. This entire process involved handling demographic information, extracting recording details, and integrating all data sources into a unified dataset.

\subsubsection{Demographic Data Handling and Imputation}
Patient demographic data, including age, sex, height, and weight, provide critical physiological context. From these, the Body Mass Index (BMI), a key indicator of body composition, was calculated for each patient ($i$) with missing BMI and available weight and height using the standard formula~\ref{eq:bmi_calc}, where $w_i$ is weight in kilograms and $h_i$ is height in centimeters.

\begin{equation}
    \mathrm{BMI}_i = \frac{w_i}{(h_i / 100)^2}
    \label{eq:bmi_calc}
\end{equation}

Real-world datasets often contain missing values. To ensure a complete dataset for model training, a process known as imputation was performed. For BMI values still missing after this calculation, a targeted approach was used, filling gaps with the mean of the available BMI values of patients from the same sex and age group ($G_j$). This choice is justified by the high symmetry of the BMI distribution, where the mean ($22.52$) and median ($22.49$) are nearly identical, motivating the use of group-specific mean values. The primary objective of selecting the mean value over the median value is to ensure that frequent occurrences of repeated values may arise, while selecting the mean value signifies its statistical characteristics, as well as the occurrence of new values. The imputation process is formalized as shown in Eq.~\ref{eq:bmi_group_mean}.

\begin{equation}
    \mathrm{BMI}_i = \frac{1}{|G_j|} \sum_{\ell \in G_j} \mathrm{BMI}_\ell
    \label{eq:bmi_group_mean}
\end{equation}
Here, $G_j$ includes only patients with available BMI before this group-mean imputation.

For other missing demographic features, more general imputation strategies were applied. Missing `age` values were replaced with the median of the entire dataset, a robust measure against outliers. Missing `sex` values were replaced with the mode (the most frequent value), which is appropriate for categorical data. Both imputation strategies are expressed in Eqs.~\ref{eq:age_impute} and \ref{eq:sex_impute}.
\begin{equation}
    \mathrm{age}_i =
    \begin{cases}
        \mathrm{median}(\{\mathrm{age}_\ell\}_\ell), & \text{if missing} \\
        \mathrm{age}_i, & \text{otherwise}
    \end{cases}
    \label{eq:age_impute}
\end{equation}
\begin{equation}
    \mathrm{sex}_i =
    \begin{cases}
        \mathrm{mode}(\{\mathrm{sex}_\ell\}_\ell), & \text{if missing} \\
        \mathrm{sex}_i, & \text{otherwise}
    \end{cases}
    \label{eq:sex_impute}
\end{equation}
Age, sex and BMI imputation was performed once on the complete patient-level demographic table before merging respiratory cycles or train-test assignments. Missing BMI was first calculated from available height and weight; missing age and sex were then filled using the full-table median and mode, respectively. After age grouping, the remaining missing BMI values were filled with the mean of available BMI values in the same sex and age group. These statistics were not fitted within training partitions or cross-validation folds. No fallback for groups without an available BMI was implemented; the saved preprocessing output contains no remaining missing age, sex or BMI values. Together with the full-dataset duration choice, this prevents interpreting the evaluation as a fully isolated assessment of generalization.
To further enhance feature representation, the continuous age variable was mapped into discrete, ordinal life-stage groups. This binning process allows the model to capture non-linear relationships between age and respiratory health (Eq.~\ref{eq:age_group}):
\begin{equation}
    \mathrm{ageGroup}_i =
    \begin{cases}
        \text{up to five}, & 0 < \mathrm{age}_i \leq 5 \\
        \text{child}, & 5 < \mathrm{age}_i \leq 12 \\
        \text{teen}, & 12 < \mathrm{age}_i \leq 18 \\
        \text{young\_adult}, & 18 < \mathrm{age}_i \leq 40 \\
        \text{middle\_aged}, & 40 < \mathrm{age}_i \leq 60 \\
        \text{senior}, & 60 < \mathrm{age}_i \leq 100
    \end{cases}
    \label{eq:age_group}
\end{equation}

\subsubsection{Recording Metadata and Dataset Integration}
Technical details about each recording, such as the acquisition mode (sequential/single channel), equipment type (stethoscope model), and chest location (e.g., tracheal, anterior/posterior), were extracted from annotation files. These features are vital for accounting for variability introduced by the data collection process itself.

A common practice in ML is to partition the data into a train-test split. The training set is utilized to train the model, and the test set, which the model has never seen before, is used to assess its performance \& generalization capability. This study used a modified patient-disjoint partition derived from the official ICBHI split. Results should be interpreted with reference to the actual partition, label definition and evaluation unit. A patient-level audit of the merged split file showed that two patients with COPD (IDs 156 and 218) have cycles in both the official training and test partitions (61 and 59 test cycles, respectively), and that 11 cycles of one pneumonia patient (ID 226) had no official assignment (a cycle-wise random fallback could place cycles of one patient in both partitions). To ensure that no patient contributes cycles to both partitions, we retain the official assignment wherever possible but force every patient into exactly one partition, as given in Eq.~\ref{eq:split_assignment}, where $n_s(p)$ is the number of cycles of patient $p$ that the official file assigns to partition $s$ (patients without any official assignment are placed in the training partition):

{
\begin{equation}
    \mathrm{split}(p) =
    \begin{cases}
        \text{test}, & n_{\text{test}}(p) > n_{\text{train}}(p) \\
        \text{train}, & \text{otherwise}
    \end{cases}
    \label{eq:split_assignment}
\end{equation}
}
The counts $n_s(p)$ use only rows with an original split assignment. This rule assigns patients 156 and 226 to training and patient 218 to testing; inferred fallback assignments are excluded from the majority counts. Relative to the merged split, 111 cycles change partition (63 from test to training and 48 from training to test).

Enforcing patient-level exclusivity reassigns cycles across the split boundary to yield 78 training patients and 48 test patients (14 healthy and 34 diseased), with no patient appearing in both partitions.

Finally, all processed data sources—cycle-level annotations, demographic data, diagnostic labels, and split assignments—were merged into a single, unified dataframe to serve as the master dataset for the experiment:
\begin{equation}
    \mathrm{df} = \mathrm{df}_{\text{cycles}} \cup \mathrm{df}_{\text{demography}} \cup \mathrm{df}_{\text{diagnosis}} \cup \mathrm{df}_{\text{split}}
    \label{eq:final_merge}
\end{equation}

\subsubsection{Final Dataset Composition and Class Imbalance}
\label{sub:3.3.3}
The final dataset, when divided according to the patient-disjoint train-test split, exhibited a significant class imbalance. This occurs when one class (in this case, "unhealthy") vastly outnumbers the other ("healthy"). As shown in Table~\ref{tab:split-distribution}, the training data contains 4,008 unhealthy samples but only 147 healthy ones. Across both partitions, the dataset comprises 6,898 respiratory cycles (4,155 in training and 2,743 in testing) from 126 patients. This imbalance poses a challenge, as a naive model could attain high accuracy simply by continuously predicting the majority class, while failing to learn the features of the minority class. Addressing this imbalance is a critical step in the model training process.

\begin{table}[htb]

\centering
\scriptsize
\caption{Distribution of patients and respiratory cycles in the patient-disjoint train and test partitions (modified patient-level assignments; see text).}
\label{tab:split-distribution}
\begin{tabular}{lp{1.5cm}p{1.5cm}p{1.5cm}p{1.5cm}p{1.5cm}p{1.5cm}}
\toprule
\textbf{Split} & \textbf{Patients} & \textbf{Healthy pat.} & \textbf{Unhealthy pat.} & \textbf{Healthy cycles} & \textbf{Unhealthy cycles} & \textbf{Total cycles} \\
\midrule
Train & 78 & 12 & 66 & 147 & 4008 & 4155 \\
Test & 48 & 14 & 34 & 175 & 2568 & 2743 \\
\bottomrule
\end{tabular}
\end{table}

\subsection{Feature Extraction}
       Feature extraction, an essential step, is used to measure the statistical significance of discriminatory features for analysis. The framework extracts features by generating log-Mel spectrograms from the lung sound signals. This process involves applying a Short-Time Fourier Transform (STFT) and a Mel filter bank to accurately predict respiratory diseases, as detailed below:
\subsubsection{Log-Mel Spectrogram Generation}
    The standardized lung sound segments were converted to log-Mel spectrograms. This multi-step process transforms the signal into a two-dimensional representation by applying a Short-Time Fourier Transform (STFT), mapping the frequencies to the perceptual Mel scale, and converting the amplitude to a logarithmic scale.
\begin{enumerate}
    \item \textbf{Short-Time Fourier Transform (STFT)}
        In this work, the STFT feature is extracted from the pre-processed lung sound signal sample.
        We used the Fast Fourier Transform (FFT) window size of 1024 samples ($\approx64ms$) and the hop length of 512 samples ($\approx32ms$), which provides sufficient resolution for analyzing lung sound patterns.The short-time Fourier transform (STFT) enables precise time-frequency analysis of lung sound samples, improving detection of overlapping symptoms such as wheezing and crackling in asthma and COPD compared to the traditional Fourier transform (FT). While the FT analyzes entire non‑stationary lung sound signals in the frequency domain, the STFT applies time‑localized frequency analysis with a Hann sliding window, yielding more informative coefficients for clinical interpretation. This time-localized frequency analysis also functions as a primary noise-mitigation layer, analogous to anomaly detection in intrusion detection systems that distinguish between environmental interference and true pathological signatures.
        We defined the STFT formulation for a lung sound sample. A given frame is represented as $\zeta(M,K)$, which denotes the Fourier transform of the lung sound signal in successive frames, as expressed in Eq.~\ref{eq:23}.

        \begin{equation} \label{eq:23}
            \zeta(M,K) = \sum_{n=0}^{N-1} s(n) \, w(n - ML) \, e^{-j2\pi Kn/N}
        \end{equation}

        Where $w(n)$ represents a windowing function applied to $N$ lung sound samples. The sliding window is located at $ML$, where $L$ stands for the shift step in samples. $N$ represents the numerical value of discrete frequencies, which is generally chosen to be a power of 2, when using the FT. The overlap between consecutive frames is $(N-L)/N$. Each frequency index $K$ corresponds to a discrete frequency $f_K = K f_s/N$, where $0 \leq K < N/2$.

        \item  \textbf{Mel Filter Bank}
        The resulting power spectrogram was then mapped to the Mel scale using a filter bank of 64 Mel filters ($n_{\text{mels}}=64$) for detailed analysis of respiratory cycles in lung sound signals. The Mel scale mimics human auditory perception by placing more resolution in lower frequencies, which are more relevant for lung sound analysis.
    \item  \textbf{Logarithmic Scale Conversion}
        The amplitude of each Mel band is log-scaled to amplify weak spectral features and suppress strong ones. We use the log-Mel spectrogram representations of lung sound samples for more robustness to variations (i.e., crackles, wheezing, and other respiratory adventitious sounds) in loudness and provided a perceptually meaningful feature space.
        Finally, the amplitude of the Mel spectrogram ($\mathbf{S}_{\text{mel}}$) was converted to a logarithmic (decibel) scale to compress the dynamic range, making the features more robust to variations in loudness. This conversion is defined in Equation~\ref{eq:log_scale}.
        \begin{equation}
        \mathbf{S}_{\text{log}} = 10 \cdot \log_{10} \left( \frac{\mathbf{S}_{\text{mel}}}{\max(\mathbf{S}_{\text{mel}})} \right)
        \label{eq:log_scale}
        \end{equation}
        Figure~\ref{fig:spectrogram_variants} depicts the waveform and log-Mel spectrogram representations of healthy and unhealthy lung sounds across various colormaps, highlighting key spectral differences.

        \begin{figure}
            \centering
            \includegraphics[width=\textwidth]{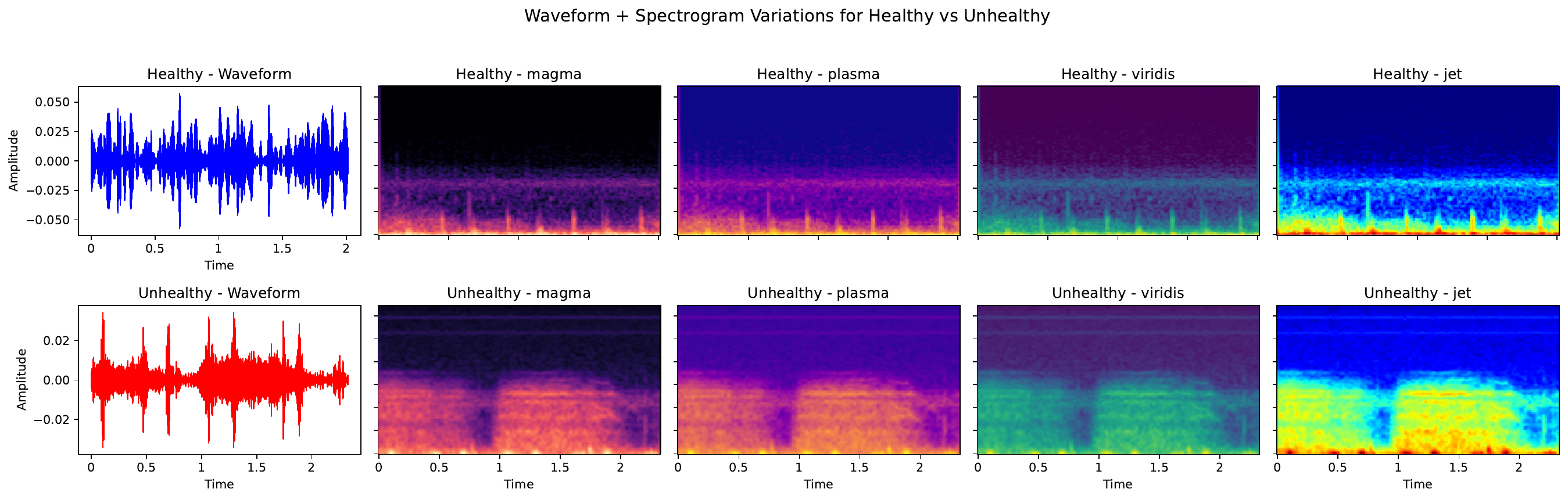}
            \caption{Waveform and log-Mel spectrogram representations for healthy (top) and unhealthy (bottom) lung sound segments using different colormaps. Distinct spectral energy patterns are noticeable, particularly in the unhealthy samples. Healthy and unhealthy refer to the patient diagnosis labels.}
            \label{fig:spectrogram_variants}
        \end{figure}
\end{enumerate}

\subsubsection{Normalization}
    As the final preprocessing step, the generated Log-Mel spectrograms ($\mathbf{S}_{\text{log}}$) were standardized. We applied fold-specific standardization. {\color{black}For each acoustic model, the mean ($\mu$) and standard deviation ($\sigma$) were computed from a strided sample of its inner-training spectrograms before class resampling. The same statistics were then applied to that model's training, inner-validation, out-of-fold and test spectrograms according to Equation~\ref{eq:zscore}, where $\epsilon$ is a small constant ($10^{-6}$) added for numerical stability.}

    \begin{equation}
        \mathbf{S}_{\text{norm}} = \frac{\mathbf{S}_{\text{log}} - \mu}{\sigma + \epsilon}
        \label{eq:zscore}
        \end{equation}
    \noindent

    The resulting normalized spectrogram, $\mathbf{S}_{\text{norm}}$, served as the final input to the CNN-LSTM model. In the cross-validation protocol the statistics are re-estimated on the inner-training portion of each fold.

\section{ConvSeqBoost framework}
\label{sec:model}
We presented a classification framework based on retrieved log-Mel spectrogram feature vectors and relevant metadata. The framework utilizes a CNN followed by an LSTM to extract temporal acoustic representations, while the second stage employs a multi-modal meta-classifier to fuse these acoustic features with patient demographics.
Figure~\ref{fig:method_pipeline} illustrates the proposed framework's architecture, which includes convolution feature extraction, the recurrent sequence modeling, and the final AdaBoost ensemble fusion layer.
The proposed framework starts with an input layer that accepts a spectrogram of the gathered features (i.e., a feature map) and sends it to the convolution layer. The convolution layer generates feature maps using the Rectified Linear Unit (ReLU) activation function. The pooling layer then reduces the dimension of the feature maps through down-sampling by summarizing the features.
The LSTM captures the sequential temporal dependencies in the long-duration pathological events extracted.
Using standard cross-entropy loss and backpropagation, the CNN-LSTM is trained for binary classification. Instead of producing a hard binary label, the final fully connected layer outputs continuous probabilities: ($P_{\text{healthy}}$) and ($P_{\text{unhealthy}}$). This retains the full spectrum of certainty in the acoustic predictions for subsequent use in the second stage.
The following subsection~\ref{sub:archi} dives deep into the architecture of the proposed ConvSeqBoost framework, detailing the structure and flow of data through its convolutional, recurrent, and classification layers.

Both building blocks (CNN-LSTM and AdaBoost) are established, and two-stage decision-level stacking is a standard late-fusion strategy; the framework therefore makes no claim of architectural novelty. Its purpose is to provide a compact, reproducible stacked baseline for combining acoustic evidence with patient metadata on a small, imbalanced clinical dataset, and to enable a controlled analysis of how much each information source contributes (Section~\ref{sec:experimental_results}). Class imbalance is handled by sampling in the first stage and by class-balanced weights in the second stage, except for MLP and KNN, which use random minority oversampling.

\subsection{Architecture of ConvSeqBoost}
\label{sub:archi}
The proposed framework consists of multiple components such as the ICBHI Dataset (input dataset), the audio signal preprocessing module, the meta and demographic data preprocessing module, the CNN-LSTM module, and the feature-set and the ML module (refer to Figure~\ref{fig:method_pipeline}).
Algorithm~\ref{alg:convseqboost} shows the pipeline of computation preprocessing stage, segmentation into respective cycles, normalization, feature extraction, and model training using CNN and LSTM by spatial and temporal features fused with metadata features.

\begin{algorithm}
\caption{End to End Data flow through ConvSeqBoost}
\label{alg:convseqboost}
\begin{algorithmic}[1]
\Require Audio recordings $\mathcal{X}$, Metadata $\mathcal{M}$
\Ensure Predicted labels $\hat{y}$
\For{each recording $x(t) \in \mathcal{X}$}
    \State Segment into respiratory cycles using annotations
    \State Pad/truncate to 4.59s $\rightarrow$ $x_k(t)$
    \State Compute STFT $\rightarrow X_{\text{STFT}}$
    \State Apply Mel filter bank: $S_{\text{mel}} \gets \text{MelFilterBank} \cdot |X_{\text{STFT}}|^2$
    \State Convert to log scale: $S_{\text{log}} \gets 10 \cdot \log_{10}(S_{\text{mel}} / \max(S_{\text{mel}}))$
    \State Normalize: $S_{\text{norm}} \gets (S_{\text{log}} - \mu)/(\sigma + \epsilon)$
\EndFor
\Statex
\For{each $S_{\text{norm}}$}
    \State Pass through CNN layers $\rightarrow$ features $F$
    \State Apply max pooling and reshape
    \State Pass through LSTM $\rightarrow$ final hidden state $h_T$
    \State Generate continuous probabilities: $\hat{p}_{\text{healthy}}, \hat{p}_{\text{unhealthy}}$
    \State {\textbf{Training patients:} probabilities from patient-grouped out-of-fold models; \textbf{test patients:} mean over the $K$ fold models}
\EndFor
\Statex
\For{each sample}
    \State Extract metadata features from $\mathcal{M}$
    \State Stacking (Decision-Level Fusion): $F_{\text{fused}} \gets [\text{metadata}, \hat{p}_{\text{unhealthy}}]$
    \State Apply ordinal encoding to age group, binary encoding to sex, and one-hot encoding to equipment and acquisition mode
\EndFor
\State {Select the number of estimators by patient-grouped cross-validation on training patients only}
\State {Train AdaBoost on the out-of-fold $F_{\text{fused}}$ of the training patients}
\State Final Output: $\hat{y} \gets \text{AdaBoost}(F_{\text{fused}})$
\end{algorithmic}
\end{algorithm}

\subsubsection{CNN-LSTM Module}
The CNN-LSTM model utilizes a hybrid deep learning architecture learns temporal and spatial patterns from log-Mel spectrograms of respiratory sounds (shown in Table~\ref{tab:layers}). It employs convolutional layers for extraction of features, an LSTM layer for sequence modeling, and fully connected layers for classification.

{\color{black}
\begin{table}
\centering
\caption{Detailed architecture of the CNN-LSTM module, showing the layer-wise configuration and updated parameter counts preserving spatial tensor geometry.}
\label{tab:layers}
\begin{tabular}{@{}llr@{}}
\toprule
\textbf{Layer / Block} & \textbf{Output Shape} & \textbf{Params.} \\
\midrule
\multicolumn{3}{@{}l}{\textbf{1. Convolutional Feature Extractor}} \\
\quad \texttt{Conv2d} & \texttt{[1, 16, 64, T]} & 160 \\
\quad \texttt{ReLU \& MaxPool2d} & \texttt{[1, 16, 32, T/2]} & 0 \\
\quad \texttt{Conv2d} & \texttt{[1, 32, 32, T/2]} & 4,640 \\
\quad \texttt{ReLU \& MaxPool2d} & \texttt{[1, 32, 16, T/4]} & 0 \\
\quad \texttt{Flatten (Spatial)} & \texttt{[1, T/4, 512]} & 0 \\
\midrule
\multicolumn{3}{@{}l}{\textbf{2. Recurrent Sequence Modeler}} \\
\quad \texttt{LSTM} & \texttt{[1, T/4, 64]} & 147,968 \\
\midrule
\multicolumn{3}{@{}l}{\textbf{3. Fully Connected Classifier}} \\
\quad \texttt{Linear} & \texttt{[1, 32]} & 2,080 \\
\quad \texttt{ReLU} & \texttt{[1, 32]} & 0 \\
\quad \texttt{Linear} & \texttt{[1, 2]} & 66 \\
\midrule[\heavyrulewidth]
\textbf{Total Trainable Params} & & \textbf{154,914} \\
\bottomrule
\end{tabular}
\end{table}
}

\paragraph{Parameters of CNN-LSTM model:}
The proposed CNN-LSTM architecture, detailed in Table~\ref{tab:layers}, is composed of three primary modules. The first is a Convolutional Feature Extractor, which processes the input log-Mel spectrograms represented as tensors of shape \texttt{[1, 1, 64, T]}, where 64 denotes the number of Mel-frequency bins and T denotes the number of temporal frames determined by the audio duration and feature extraction settings. This module consists of two blocks: an initial \texttt{Conv2d} layer with 16 filters, followed by a \texttt{ReLU} activation and \texttt{MaxPool2d}, and a second \texttt{Conv2d} layer with 32 filters, also followed by \texttt{ReLU} and \texttt{MaxPool2d}. This convolutional frontend contains 4,800 parameters and is responsible for learning hierarchical time-frequency features from the audio data.
{\color{black}
Additionally, the resultant feature map derived from the convolutional module is intentionally flattened across both the channel and mel-frequency dimensions rather than pooled in order to avoid the spatial collapse of acoustic information. For every temporal step, this results in a 512-dimensional feature vector (32 channels $\times$ 16 mel-frequency bins). This sequence-aware tensor is then passed to the second module, a Recurrent Sequence Modeler consisting of a single \texttt{LSTM} layer with 64 units. Following the preservation of spatial feature geometry, the LSTM receives a 512-dimensional feature vector at each time step (32 channels $\times$ 16 mel-frequency bins), resulting in 147,968 trainable parameters.
}
The purpose of this layer is to capture the temporal dependencies and sequential patterns present in the respiratory cycles.

In our own ablation under the out-of-fold protocol (Section~\ref{sec:lstm_ablation}), the reported results for 32, 64 and 128 hidden units do not establish a clear advantage; 64 units is therefore retained as a compact choice and not as a demonstrated optimum.
Finally, the sequence-aware features from the LSTM are fed into a Fully Connected Classifier. This third module uses a \texttt{Linear} layer to project the features down to a 32-dimensional space, followed by a \texttt{ReLU} activation. A final \texttt{Linear} layer then produces the logits for the two output classes (healthy/unhealthy). The entire model comprises a total of 154,914 trainable parameters.

\subsubsection{Multi-modal Decision-Level Stacking}
\label{sec:multimodal}
To combine acoustic predictions with metadata, we developed a decision-level stacking strategy, a form of multi-modal fusion that combines high-level acoustic summaries from lung sounds with patient metadata.

The fusion process integrates two primary sources of information:
\begin{enumerate}
    \item \textbf{Learned Audio Summaries:} We consider lung audio features consisting of the output predictions from our pre-trained CNN-LSTM model, which serve as a high-level feature summary of the complex patterns found in the lung sound spectrograms. For the training patients these predictions are out-of-fold, i.e., produced by models that did not see the patient during training.

    \item \textbf{Demographic and Recording Metadata:} This includes static but highly relevant patient demographic metadata such as sex, age, \& Body Mass Index (BMI), along with technical details like the recording equipment and acquisition mode.
\end{enumerate}

The AdaBoost meta-classifier receives a single vector created by concatenating these different feature sets. We developed two separate feature sets.

The first set, $F_1$, contains $P_{\text{unhealthy}}$, ordinal age group, binary sex and BMI. This baseline set excludes all technical metadata, so that the effect of adding the hardware information can be inspected in the ablations of Section~\ref{sec:experimental_results}.

The second set, $F_2$, represents the fully hardware-aware configuration, adding one-hot encoded equipment and acquisition mode to $F_1$. Equipment and acquisition-mode categories were enumerated from the complete dataset. Standardization in stage-2 pipelines was fitted within each training fold. Feature contributions are assessed using the held-out input ablations in Table~\ref{tab:ablation_inputs}.

\subsubsection{Meta-Classifier Module (AdaBoost)}
\label{sec:metaclassifier}
The AdaBoost (Adaptive Boosting) algorithm is an ensemble learning algorithm that was introduced by \cite{FREUND1997119}. In our framework, the AdaBoost module acts as the final meta-classifier in our architecture, refining the initial audio-based soft probabilities by weighting them against structured clinical and technical context. It integrates multiple weak classifiers \( h_t(x) \), where each weak classifier focuses more on the training instances misclassified by its predecessors. In our implementation, the AdaBoost module utilizes shallow decision trees (decision stumps) as the base classifiers and iteratively refines their contribution through weighted training and adaptive voting, where each classifier is assigned a confidence weight \( \alpha_t \) based on its classification accuracy. Over \( T \) boosting rounds, these weighted predictions are aggregated to form a strong final classifier \(H(x)\).

\begin{equation}
H(x) = \text{sign} \left( \sum_{t=1}^{T} \alpha_t h_t(x) \right),
\label{eq:adaboost_main}
\end{equation}

By aggregating weak learners with performance-based weights, AdaBoost constructs a robust classifier that reduces both bias and variance under noisy conditions (see Equation~\ref{eq:adaboost_main}). While alternative classifiers such as Support Vector Machines (SVM) were systematically evaluated, the number of estimators and classifier family are selected via patient-grouped cross-validation on training patients only, and AdaBoost is retained as the meta-classifier for architectural continuity and compact footprint.

\subsection{Class Imbalance Handling and Training Strategy}
\label{training}
The lung sound audio recording sample is divided into individual respiratory cycles based on annotated timestamps (t) to process the respiratory sounds. Each segmented lung sound sample is transformed to a Mel spectrogram representation using a short-time Fourier transform (STFT) with parameters \( n\_fft = 1024 \), \( hop\_length = 512 \), and \( n\_mels = 64 \), as per Librosa's standard feature extraction pipeline. The resulting spectrogram is normalized and passed as a \(64\times T\) tensor to the proposed framework using the CNN-LSTM model  for respiratory disease classification.
To compensate for the significant class imbalance in the model training lung sound data, where healthy recordings (i.e., label 0) are vastly outnumbered by abnormal ones (label 1), we used three sampling methods  for respiratory disease classification. These approaches are (1) undersampling, (2) oversampling, and (3) hybrid sampling to address data imbalance in the lung sound signals. Sampling is applied only to the training portion of each fold (never to the inner validation set or the test partition).

\begin{table}[htb]

\centering
\scriptsize
\caption{Class distributions in the patient-disjoint training partition before and after applying sampling techniques. The notation \textbf{1 / 0} refers to the number of \textbf{abnormal (1)} and \textbf{healthy (0)} samples, respectively. The test set (2,743 samples) remained unchanged; within the cross-validation protocol, sampling is re-applied to the training part of every fold only.}
\label{tab:sampling}
\begin{tabular}{lccc}
\toprule
\textbf{Sampling Strategy} & \textbf{Before (1 / 0)} & \textbf{After (1 / 0)} & \textbf{Train Samples} \\
\midrule
Undersampling & 4008 / 147 & 147 / 147 & 294 \\
Oversampling & 4008 / 147 & 4008 / 4008 & 8016 \\
Hybrid sampling & 4008 / 147 & 2077 / 2077 & 4154 \\
\bottomrule
\end{tabular}
\end{table}

Table~\ref{tab:sampling} presents the class distributions of the lung‑sound signal samples before and after pre‑processing to address data sparsity using undersampling, oversampling, and hybrid sampling techniques, enabling assessment of data quality.
In the model's original training set, we had only 147 healthy lung sound samples and 4,008 abnormal ones. Undersampling balanced the classes by reducing the majority class to match the minority, resulting in 147 samples per class. Oversampling, in contrast, increased the number of healthy samples to match the abnormal class using Random Oversampling (ROS), creating a balanced dataset of 4,008 samples per class. Hybrid sampling provided a middle ground by partially reducing the majority class and boosting the minority class, leading to 2,077 samples per class. Among these strategies, hybrid sampling was selected as the final training setup because it partially reduces majority-class dominance while limiting minority-class duplication, providing a balanced input distribution for the two-stage pipeline without claiming that the second stage eliminates first-stage duplication effects. The three strategies are compared under the patient-disjoint evaluation protocol in Table~\ref{tab:sampling_comparison}; the downstream fused results vary across strategies (Table~\ref{tab:master_results}), and the choice is reported but not claimed to be optimal.

The unhealthy-class Softmax probabilities, generated by the trained CNN-LSTM modules across the three strategies were then concatenated with the demographic and technical metadata. The combined vectors were later tested using nine classic ML classifiers on the patient-disjoint test partition, which is evaluated for each configuration, whereas all selection (estimator count, classifier family, early stopping) uses training patients only. As the next Results section explains, the \textbf{Hybrid Sampling} approach, with the AdaBoost meta-classifier alongside it, was the configuration retained for the ConvSeqBoost framework. Its test performance is, however, equal to that of metadata-only models and of an age rule, as analysed in Section~\ref{sec:experimental_results}.

\section{Experimental Results and Analysis}
\label{sec:experimental_results}
We assess the proposed framework's efficacy using various standard settings.
The saved run log records CUDA training for the main architectural evaluation and CPU execution for the later sampling and hidden-unit reruns, which reused the cached hybrid 64-unit predictions. The saved CPU environment records Python 3.13, PyTorch 2.14.1 CPU, Librosa 0.11.0, scikit-learn 1.6.1 and XGBoost 3.4.1; it does not establish the software versions of the earlier CUDA session. Patient-grouped fold assignment uses seed 42; out-of-fold acoustic models use seeds 42--46, and leave-one-device-out models use seed 142.
While the compact parameter count (154,914 parameters, 0.62~MB (0.59~MiB) in FP32) describes one acoustic model, actual real-time execution on embedded stethoscope hardware was not tested in this study and remains for future work.

\subsection{Patient-Disjoint Evaluation Protocol}
\label{sec:protocol}

The evaluation uses patient-disjoint partitions and out-of-fold stacking. Whole-dataset preprocessing choices limit interpretation as a fully isolated assessment of generalization. The procedure is described below:
\begin{enumerate}
    \item \textbf{Partition.} The patient-disjoint partition of Section~\ref{sec:dataset} is used (78 training and 48 test patients); the test partition is evaluated for each configuration and is not used to select the classifier family, estimator count or early-stopping epoch.
    \item \textbf{Out-of-fold stage 1.} The training patients are divided into $K=5$ patient-grouped, class-stratified folds. For each fold a CNN-LSTM is trained on the other four folds (Adam, learning rate $2\times10^{-4}$, batch size 64, at most 30 epochs); early stopping (patience 3) uses a patient-disjoint inner validation subset ($\approx$1/6 of the training-fold patients) with a class-balanced cross-entropy loss. The held-out fold receives out-of-fold probabilities, and the test probability is the mean of the five fold models. Sampling and normalization statistics are computed inside each training portion.
    \item \textbf{Stage 2.} AdaBoost and the other classifiers are trained on the out-of-fold probabilities and metadata of the training patients with class-balanced sample or class weights, except for MLP and KNN, which use random minority oversampling. The number of estimators ($\{10,20,50,100,200\}$) is selected by patient-grouped cross-validation (pooled binary balanced accuracy, ties resolved towards fewer estimators); no classifier or setting is excluded because of its specificity.
Stage-2 cross-validation reuses stage-1 out-of-fold probabilities generated once across all training folds; stage 1 is not refitted within each stage-2 split. The acoustic features used to fit a stage-2 fold can therefore depend on patients and labels from its validation fold. These internal CV scores are not fully nested and may be optimistic.
    \item \textbf{Uncertainty.} 95\% confidence intervals are obtained by resampling \emph{patients} with replacement (1,000 resamples for the full test partition and 500 for the restricted subset), so that patients with many cycles do not create misleading precision. Patient-level results aggregate cycles by the mean of the cycle probabilities (threshold 0.5).
    \item \textbf{Controls.} A single-device pediatric subset (Meditron recordings of patients aged 12 or younger) restricts device and age variation but does not eliminate all potential confounding, and a leave-one-device-out experiment evaluates the audio model on stethoscopes unseen during training.
\end{enumerate}

\subsection{Evaluation Metrics}
\label{sec:eval-metrics}
Unless labelled patient-level, the reported metrics are calculated from pooled respiratory cycles and therefore weight patients according to their number of cycles. Patient-level metrics use one prediction per patient, obtained by averaging cycle probabilities and applying threshold 0.5. Patient-clustered confidence intervals for pooled-cycle metrics do not change that evaluation unit.
We employ four evaluation metrics to assess classification performance across healthy and abnormal respiratory categories: specificity, sensitivity, the binary balanced accuracy, and overall accuracy.
\begin{enumerate}
    \item \textbf{Accuracy:}
Accuracy represents the overall percentage of correct predictions across all classes. It is defined in Equation~\ref{eq:accuracy}. Given the pronounced class imbalance in the dataset, accuracy alone is not a reliable metric for evaluating model performance.
{\small
\begin{equation}
\text{Accuracy} = \frac{TP + TN}{TP + TN + FP + FN} \times 100
\label{eq:accuracy}
\end{equation}
}
\item \textbf{Sensitivity and Specificity}
Sensitivity measures the proportion of correctly identified positive (abnormal) cases, while specificity quantifies the proportion of correctly identified negative (healthy) cases. Their respective formulations are shown in Equations~\ref{eq:sensitivity} and~\ref{eq:specificity}. In healthcare, a balance between both sensitivity and specificity is important—because missing a sick patient or misidentifying a healthy one can be equally harmful.
{\small
\begin{equation}
\text{Sensitivity} = \frac{TP}{TP + FN} \times 100
\label{eq:sensitivity}
\end{equation}
}
\hspace{0.05\linewidth}
{\small
\begin{equation}
\text{Specificity} = \frac{TN}{TN + FP} \times 100
\label{eq:specificity}
\end{equation}
}
\item \textbf{Binary Balanced Accuracy}
For the binary diagnosis-label task, binary balanced accuracy (BA) is determined as the mean of sensitivity and specificity, as shown in Equation~\ref{eq:icbhi_score}, offering a balanced assessment of model performance without favoring any particular class, unlike accuracy.
{\small
\begin{equation}
\text{Binary Balanced Accuracy} = \frac{\text{Sensitivity} + \text{Specificity}}{2}
\label{eq:icbhi_score}
\end{equation}
}
Here, \( TP \), \( TN \), \( FP \), and \( FN \) refer to the true positives, true negatives, false positives, and false negatives, respectively, as derived from a confusion matrix.

{\color{black}
\item \textbf{95\% Confidence Intervals (Patient-Clustered Bootstrapping)}
Respiratory cycles of the same patient are strongly correlated, so a cycle-level bootstrap would give misleading precision. We therefore resample patients with replacement (1,000 resamples of the full test partition and 500 for the restricted subset) and recompute the metrics from the pooled cycles of the resampled patients, and report the 2.5th and 97.5th percentiles as the 95\% Confidence Interval (CI). The intervals quantify the uncertainty due to the finite number of test patients (48, of whom only 14 are healthy) for a fixed trained model; they do not capture training-run variability. Bootstrap seeds are 1 for stage-2 results, 2 for the restricted subset, 3 for late fusion, 4 for modified-partition rules, 5 for the architectural ablation, 11 for the sampling comparison, and 0 for the original-partition rules and leave-one-device-out results. The CNN-LSTM intervals in Tables~\ref{tab:sampling_comparison} and~\ref{tab:arch_ablation} differ because the same fixed predictions were resampled using seeds 11 and 5, respectively.
}

\end{enumerate}

\subsection{CNN-LSTM Performance}
\begin{figure}
    \centering
    {\includegraphics[width=\textwidth]{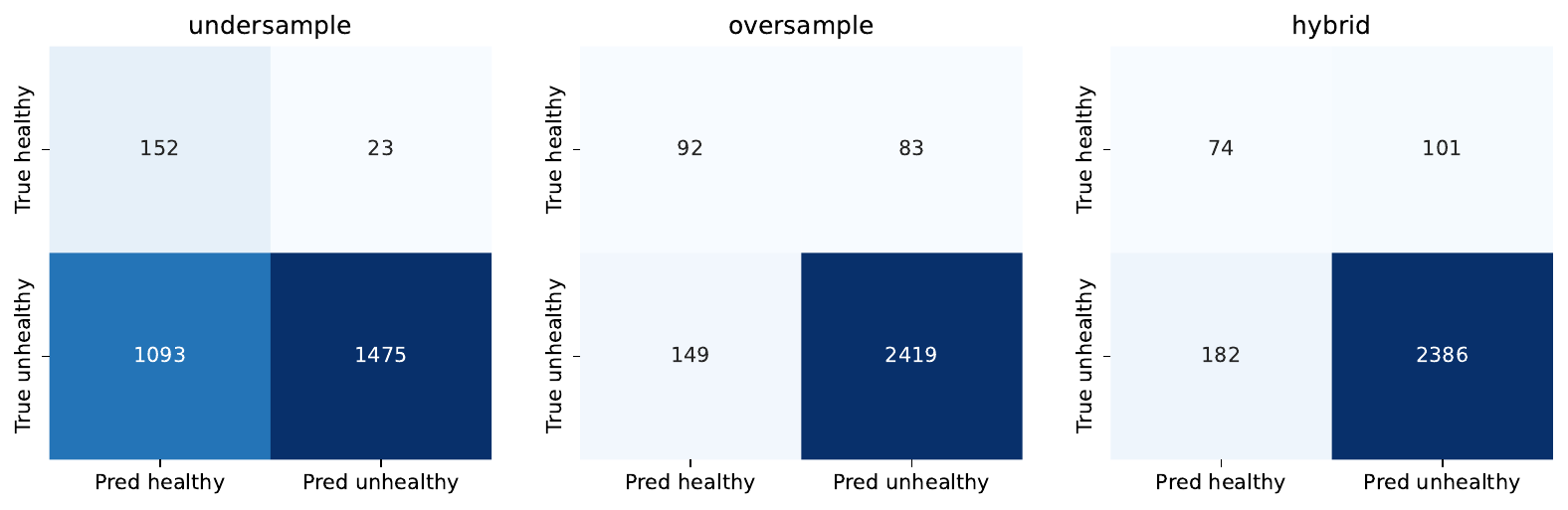}}
    \caption{Confusion matrices of baseline CNN-LSTM acoustic predictions across different sampling strategies (patient-disjoint test partition; under-sampling, over-sampling and hybrid sampling from left to right).}
    \label{fig:4}
\end{figure}

Model performance of the CNN-LSTM module was assessed using confusion matrices (Figure~\ref{fig:4}) and quantitatively measured via accuracy, specificity, sensitivity, and the binary balanced accuracy, as defined in Section~\ref{sec:eval-metrics}.

{\color{black}
To establish the predictive baseline of the learned acoustic features prior to multi-modal fusion, we evaluated the raw continuous probabilities ($P_{\text{healthy}}$, $P_{\text{unhealthy}}$) using a standard confidence threshold ($P_{\text{unhealthy}} \geq 0.5$). The results are detailed in Table~\ref{tab:sampling_comparison}.
}

\begin{table}[htb]

\centering
\scriptsize
\caption{Baseline acoustic performance of the CNN-LSTM module (Stage 1) on pooled cycles from the patient-disjoint test partition (threshold 0.5, patient-clustered 95\% CI for BA).}
\label{tab:sampling_comparison}
\begin{tabular}{lp{1cm}ccp{1cm}cc}
\toprule
\textbf{Sampling Method} & \textbf{Accuracy (\%)} & \textbf{Sp. (\%)} & \textbf{Se. (\%)} & \textbf{BA (\%)} & \textbf{95\% CI} & \textbf{AUC} \\
\midrule
Under-sampling & 59.31 & 86.86 & 57.44 & 72.15 & 63.4--79.7 & 0.740 \\
Over-sampling & 91.54 & 52.57 & 94.20 & 73.38 & 63.0--83.9 & 0.880 \\
Hybrid-Sampling & 89.68 & 42.29 & 92.91 & 67.60 & 57.3--78.1 & 0.880 \\
\bottomrule
\end{tabular}
\end{table}

The standalone CNN-LSTM module exhibits trade-offs between sensitivity and specificity depending on the sampling strategy. Over-sampling gives the highest binary balanced accuracy (73.38\%, 95\% CI 63.0--83.9) with a sensitivity of 94.20\% but a specificity of only 52.57\%; under-sampling trades sensitivity (57.44\%) for specificity (86.86\%) and reaches 72.15\% (63.4--79.7); hybrid sampling reaches 67.60\% (57.3--78.1). The confidence intervals overlap widely; the reported point estimates do not establish a clear performance advantage. The AUC of the acoustic probability is 0.88 for hybrid and over-sampling and 0.74 for under-sampling. Importantly, the out-of-fold AUC of the hybrid model on the training patients is only 0.71 (0.65 for over-sampling and 0.47 for under-sampling), and Section~\ref{sec:ctrl} shows lower observed discrimination within a single-device pediatric subset, consistent with the influence of age and recording-device differences.

\subsection{ConvSeqBoost Performance}
\label{sec:convseq}
We compared the performance of the proposed framework across nine ML classifiers. To systematically evaluate the impact of feature composition and examine the effect of including recording metadata, two distinct feature sets were curated.

{\color{black}
Feature Set 1 ($F_1$) represents the pure \textbf{Clinical Core}. It tests the core hypothesis of our multi-modal framework by fusing the CNN-LSTM module's continuous acoustic probability ($P_{\text{unhealthy}}$) strictly with physiological demographic metadata (Ordinal Age Group, Binary Sex, BMI). Feature Set 2 ($F_2$) represents the \textbf{Hardware-Aware} configuration, which reintroduces technical metadata (Equipment, Acquisition Mode) to assess the effect of including recording information. Their respective performance metrics are summarized in Table~\ref{tab:master_results}.
}

\begin{table*}[htb]

\centering
\scriptsize
\caption{Performance across sampling strategies and nine classifiers on the patient-disjoint test partition, for Feature Set 1 ($F_1$, left) and Feature Set 2 ($F_2$, right). Metrics are calculated from pooled cycles; CIs are patient-clustered bootstrap intervals for BA. $^\dagger$: configuration selected by patient-grouped cross-validation within each sampling strategy and feature set on the training patients only (selection did not use test performance). No learned configuration in Table~\ref{tab:master_results} exceeds 96.92\% on the patient-disjoint test split (compared with 96.92\% for the age rule).}
\label{tab:master_results}
\resizebox{\textwidth}{!}{
\begin{tabular}{llcccccccc}
\toprule
\textbf{Strategy} & \textbf{Classifier} & \textbf{Sens} & \textbf{Spec} & \textbf{BA} & \textbf{95\% CI} & \textbf{Sens} & \textbf{Spec} & \textbf{BA} & \textbf{95\% CI} \\
\midrule
Hybrid & SVM & 99.61 & 37.14 & 68.38 & 56.3--82.5 & 99.30 & 31.43 & 65.36 & 55.0--77.4 \\
 & Log. Regression & 93.85 & 100.00 & 96.92 & 93.8--99.1 & 93.30 & 100.00 & 96.65 & 93.2--98.9 \\
 & AdaBoost$^\dagger$ & 93.85 & 100.00 & 96.92 & 93.8--99.1 & 93.85 & 100.00 & 96.92 & 93.8--99.1 \\
 & MLP & 97.20 & 61.71 & 79.45 & 66.5--93.5 & 97.70 & 68.57 & 83.14 & 69.6--95.8 \\
 & Grad. Boosting & 95.25 & 62.29 & 78.77 & 65.3--92.7 & 95.21 & 65.14 & 80.18 & 66.5--94.5 \\
 & KNN & 97.08 & 62.29 & 79.68 & 66.1--91.4 & 97.08 & 62.29 & 79.68 & 66.1--91.4 \\
 & Decision Tree & 95.99 & 53.71 & 74.85 & 61.6--88.1 & 96.18 & 52.57 & 74.38 & 60.6--88.1 \\
 & Random Forest & 97.20 & 42.86 & 70.03 & 57.2--83.3 & 97.20 & 35.43 & 66.31 & 54.6--81.0 \\
 & XGBoost & 95.21 & 70.29 & 82.75 & 68.9--95.0 & 95.25 & 70.29 & 82.77 & 69.0--95.0 \\
\midrule
Oversample & SVM & 97.70 & 30.29 & 63.99 & 53.4--75.4 & 98.52 & 24.00 & 61.26 & 49.5--74.6 \\
 & Log. Regression & 93.85 & 100.00 & 96.92 & 93.8--99.1 & 94.08 & 90.29 & 92.18 & 83.9--97.6 \\
 & AdaBoost$^\dagger$ & 95.21 & 80.00 & 87.61 & 74.4--98.0 & 93.85 & 100.00 & 96.92 & 93.8--99.1 \\
 & MLP & 97.74 & 42.86 & 70.30 & 57.9--83.0 & 97.20 & 52.00 & 74.60 & 61.3--87.3 \\
 & Grad. Boosting & 95.79 & 69.71 & 82.75 & 69.8--94.4 & 95.72 & 66.29 & 81.00 & 68.6--92.9 \\
 & KNN & 97.51 & 51.43 & 74.47 & 62.5--86.2 & 97.51 & 51.43 & 74.47 & 62.5--86.2 \\
 & Decision Tree & 97.35 & 40.57 & 68.96 & 56.8--81.2 & 97.43 & 40.57 & 69.00 & 56.9--81.3 \\
 & Random Forest & 97.43 & 28.00 & 62.72 & 52.4--75.3 & 97.31 & 28.00 & 62.66 & 52.3--75.3 \\
 & XGBoost & 96.11 & 69.71 & 82.91 & 69.5--93.8 & 96.11 & 69.71 & 82.91 & 69.5--93.8 \\
\midrule
Undersample & SVM & 98.25 & 28.00 & 63.12 & 52.5--76.2 & 98.36 & 35.43 & 66.90 & 54.9--80.6 \\
 & Log. Regression & 93.85 & 100.00 & 96.92 & 93.8--99.1 & 93.77 & 100.00 & 96.89 & 93.7--99.1 \\
 & AdaBoost$^\dagger$ & 95.17 & 85.71 & 90.44 & 78.9--98.6 & 95.17 & 85.14 & 90.16 & 78.8--98.3 \\
 & MLP & 97.78 & 48.00 & 72.89 & 59.9--87.4 & 98.75 & 68.57 & 83.66 & 70.6--95.3 \\
 & Grad. Boosting & 97.51 & 43.43 & 70.47 & 58.4--83.5 & 97.39 & 48.57 & 72.98 & 60.7--86.4 \\
 & KNN & 96.46 & 61.71 & 79.08 & 67.1--89.1 & 96.46 & 61.71 & 79.08 & 67.1--89.1 \\
 & Decision Tree & 98.25 & 32.57 & 65.41 & 54.3--79.6 & 98.25 & 32.57 & 65.41 & 54.3--79.6 \\
 & Random Forest & 98.87 & 26.29 & 62.58 & 52.5--75.2 & 98.87 & 26.29 & 62.58 & 52.5--75.2 \\
 & XGBoost & 95.29 & 67.43 & 81.36 & 68.0--93.5 & 95.29 & 68.00 & 81.64 & 68.4--94.0 \\
\bottomrule
\end{tabular}
}
\end{table*}

Under the patient-disjoint evaluation protocol, the CV-selected configurations (marked $^\dagger$) with hybrid sampling reach a binary balanced accuracy of 96.92\% on both feature sets (95\% CI 93.8--99.1 for both; sensitivity 93.85\%, specificity 100\%). This equals the score of a one-line age rule (Table~\ref{tab:rules}) and the metadata-only models (Table~\ref{tab:ablation_inputs}), and no sampling strategy or classifier in Table~\ref{tab:master_results} exceeds it. The agreement with the age rule is consistent with reliance on demographic shortcuts, but does not establish that the audio contains no diagnostic information. In particular, the 100\% specificity of logistic regression and AdaBoost is consistent with the age rule and does not establish generalization: these models classify all healthy test patients correctly while missing the seven diseased children younger than five. The classifier is therefore chosen by cross-validation on training patients only, not by test specificity. Differences across other classifiers (such as SVM, k-NN, or tree ensembles) reflect varying sensitivity to class imbalance and out-of-fold probability distributions under cross-validated selection rather than tuning on the test partition. The classifier is therefore chosen by cross-validation on training patients only, not by test specificity.

\subsubsection{Input Ablation and Trivial-Rule Baselines}
\label{sec:ablation}

To isolate the contribution of each information source, Table~\ref{tab:ablation_inputs} compares audio-only, metadata-only, device-only and combined inputs with identical stage-1 probabilities, patient partition and classifier settings. Metadata-only AdaBoost reaches 96.92\% (95\% CI 93.8--99.1), the same as the full model ($F_2$), and device-only inputs reach 93.79\% (88.3--97.6). The audio probability alone, evaluated with logistic regression because the single-feature AdaBoost collapsed to a constant prediction, reaches 78.88\% (67.3--87.8; AUC 0.88), clearly below the metadata. Adding the audio probability to the metadata does not change the test score (96.92\% for $F_1$ and $F_2$), and the gain of the fused model over the audio-only module is consistent with the predictive contribution of metadata in this partition.

Table~\ref{tab:rules} provides descriptive rule benchmarks.
 A rule that labels every patient aged 12 years or younger as healthy and everyone else as diseased achieves Se 93.81\%, Sp 100\% and a binary balanced accuracy of 96.90\% (95\% CI 93.6--99.0) on the original merged test partition (official assignments plus inferred fallback), and 96.92\% on the patient-disjoint partition; a rule based only on the Meditron stethoscope reaches 94.50\% (89.6--97.9) on the original merged test partition and 93.79\% on the patient-disjoint partition. Late fusion of the audio probability with a metadata model does not improve on the metadata alone.

\begin{table*}[htb]

\centering
\scriptsize
\caption{Input-set ablation with identical out-of-fold stage-1 probabilities, patient split and classifier settings (hybrid sampling, CNN-LSTM). CV BA is the pooled-cycle binary balanced accuracy from patient-grouped cross-validation used for model selection; test columns are reported for each configuration. BA and AUC are calculated from pooled cycles except the explicitly labelled patient-level column; CIs are patient-clustered intervals for pooled-cycle BA. ``Subset'' denotes the restricted pediatric test subset (Meditron recordings of patients aged 12 or younger only; 14 healthy and 7 unhealthy patients). The single-feature audio-only AdaBoost collapsed to a constant prediction, so audio-only should be read from the logistic-regression row.}
\label{tab:ablation_inputs}
\resizebox{\textwidth}{!}{
\begin{tabular}{llccccccccc}
\toprule
\textbf{Inputs} & \textbf{Clf.} & \textbf{CV BA} & \textbf{Se} & \textbf{Sp} & \textbf{BA} & \textbf{95\% CI} & \textbf{AUC} & \textbf{Patient-level BA} & \textbf{Subset BA} & \textbf{Subset AUC} \\
\midrule
Audio only & AdaBoost & 63.5 & 0.00 & 100.00 & 50.00 & 50.0--50.0 & 0.50 & 50.0 & 50.0 & 0.50 \\
 & Log. Regr. & 66.0 & 80.61 & 77.14 & 78.88 & 67.3--87.8 & 0.88 & 75.2 & 50.6 & 0.53 \\
Metadata only (age group, sex, BMI) & AdaBoost & 80.4 & 93.85 & 100.00 & 96.92 & 93.8--99.1 & 0.97 & 89.7 & 50.0 & 0.50 \\
 & Log. Regr. & 80.1 & 93.85 & 100.00 & 96.92 & 93.8--99.1 & 0.96 & 89.7 & 50.0 & 0.32 \\
Device only (equipment, acq.) & AdaBoost & 89.8 & 87.58 & 100.00 & 93.79 & 88.3--97.6 & 0.94 & 85.3 & 50.0 & 0.50 \\
 & Log. Regr. & 89.8 & 87.58 & 100.00 & 93.79 & 88.3--97.6 & 0.94 & 85.3 & 50.0 & 0.50 \\
Metadata + Device & AdaBoost & 89.1 & 93.85 & 100.00 & 96.92 & 93.8--99.1 & 0.97 & 89.7 & 50.0 & 0.50 \\
 & Log. Regr. & 79.6 & 93.30 & 100.00 & 96.65 & 93.2--98.9 & 0.97 & 88.2 & 50.0 & 0.52 \\
Audio + Metadata ($F_1$) & AdaBoost & 87.0 & 93.85 & 100.00 & 96.92 & 93.8--99.1 & 0.97 & 89.7 & 50.0 & 0.44 \\
 & Log. Regr. & 80.1 & 93.85 & 100.00 & 96.92 & 93.8--99.1 & 0.96 & 89.7 & 50.0 & 0.38 \\
Audio + Device & AdaBoost & 89.8 & 87.58 & 100.00 & 93.79 & 88.3--97.6 & 0.93 & 85.3 & 50.0 & 0.46 \\
 & Log. Regr. & 89.8 & 87.58 & 100.00 & 93.79 & 88.3--97.6 & 0.96 & 85.3 & 50.0 & 0.53 \\
Audio + Metadata + Device ($F_2$) & AdaBoost & 87.0 & 93.85 & 100.00 & 96.92 & 93.8--99.1 & 0.97 & 89.7 & 50.0 & 0.44 \\
 & Log. Regr. & 79.6 & 93.30 & 100.00 & 96.65 & 93.2--98.9 & 0.97 & 88.2 & 50.0 & 0.48 \\
\bottomrule
\end{tabular}
}
\end{table*}

\begin{table*}[htb]

\centering
\scriptsize
\caption{Trivial metadata rules on the original merged test partition (top) and rules/late-fusion alternatives on the patient-disjoint test partition (bottom). A one-line age rule reaches 96.90\% pooled-cycle BA on the original merged test partition. The patient-level BA column uses one aggregated prediction per patient; CIs refer to pooled-cycle BA.}
\label{tab:rules}
\resizebox{\textwidth}{!}{
\begin{tabular}{lccccc}
\toprule
\textbf{Predictor (no stage-2 learning for rules)} & \textbf{Se} & \textbf{Sp} & \textbf{BA} & \textbf{95\% CI} & \textbf{Patient-level BA} \\
\midrule
Rule A: age $\leq 12$ -> healthy, else unhealthy & 93.81 & 100.00 & 96.90 & 93.6--99.0 & 88.9 \\
Rule B: Meditron -> healthy, other stethoscope -> unhealthy & 89.01 & 100.00 & 94.50 & 89.6--97.9 & 86.1 \\
Rule C: unhealthy if age $>12$ OR non-Meditron & 93.88 & 100.00 & 96.94 & 93.6--99.0 & 90.3 \\
Rule D: always unhealthy & 100.00 & 0.00 & 50.00 & 50.0--50.0 & 50.0 \\
\midrule
late mean(audio, metadata LR) & 93.85 & 100.00 & 96.92 & 93.4--99.1 & 89.7 \\
late max(audio, metadata LR) & 97.78 & 42.29 & 70.03 & 59.9--80.5 & 64.9 \\
late mean(audio, metadata+device LR) & 93.96 & 96.00 & 94.98 & 89.7--98.3 & 86.1 \\
late max(audio, metadata+device LR) & 97.78 & 42.29 & 70.03 & 59.9--80.5 & 64.9 \\
RULE: age $\leq 12$ -> healthy else unhealthy & 93.85 & 100.00 & 96.92 & 93.3--99.0 & 89.7 \\
RULE: Meditron -> healthy else unhealthy & 87.58 & 100.00 & 93.79 & 88.2--97.7 & 85.3 \\
\bottomrule
\end{tabular}
}
\end{table*}

\begin{figure}[htb]
    \centering
    {\includegraphics[width=0.85\linewidth]{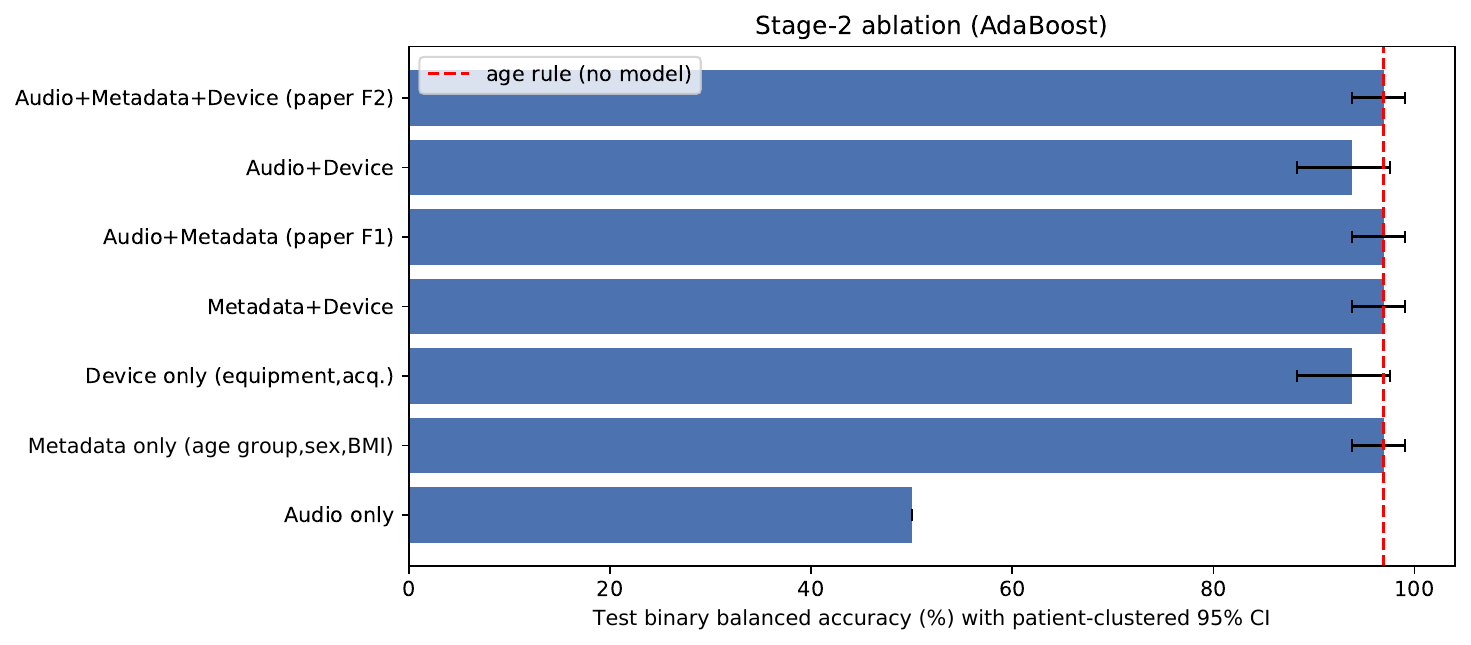}}
    \caption{Test pooled-cycle binary balanced accuracy of AdaBoost for each input set with patient-clustered 95\% confidence intervals; the dashed line marks the age rule.}
    \label{fig:ablation_bar}
\end{figure}

\subsubsection{Restricted Pediatric Subset and Patient-Level Analysis}
\label{sec:ctrl}

\begin{figure}[htb]
    \centering
    {\includegraphics[width=0.45\linewidth]{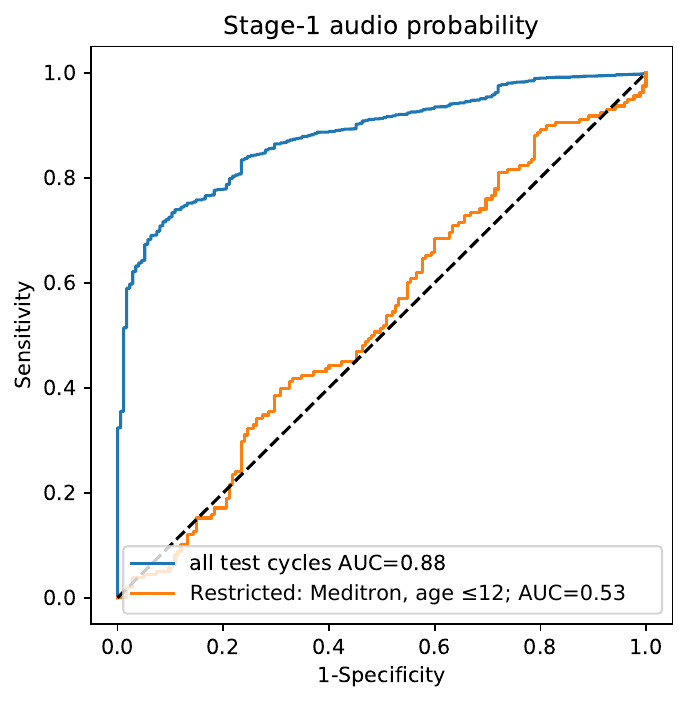}}
    \caption{ROC curve of the stage-1 audio probability on all test cycles and on the restricted pediatric subset.}
    \label{fig:roc}
\end{figure}

To examine acoustic discrimination within a narrower population, we evaluated the models on a single-device pediatric subset, i.e., Meditron recordings of patients aged 12 or younger (333 test cycles; 14 healthy and 7 diseased patients). In this small subset, the evaluated models show limited observed discrimination (Table~\ref{tab:ablation_inputs}, last columns: BA $\approx$ 50\%, AUC 0.32--0.53), and the stage-1 audio probability has a cycle-level AUC of 0.53 (CNN-LSTM), 0.45 (CNN only) and 0.52 (LSTM only), against 0.88--0.90 on all test cycles (Table~\ref{tab:ctrl_auc}; Figure~\ref{fig:roc}). At the patient level (mean probability) the AUC is 0.41--0.47. The mean stage-1 probability of unhealthy for patients aged five or younger is 0.52 for healthy and 0.55 for diseased patients, compared with 0.76 for adults. These probabilities are consistent with age-related differences in the acoustic predictions. The subset is small (21 patients) and the intervals are wide, so the result should be read as limited observed acoustic discrimination within this subset, not as proof that no acoustic signal exists.

At the patient level, the full model has a binary balanced accuracy of 89.71\% (sensitivity 79.4\% = 27 of 34 diseased test patients; specificity 100\% = 14 of 14 healthy patients): all 7 patients younger than five with URTI or bronchiolitis are missed, while the cycle-level score of 96.92\% is dominated by the 2,410 adult cycles of COPD and other patients that are trivially classified. A patient-level analysis in which every patient contributes equally therefore reduces the score and exposes the weakness on the clinically difficult group.

\begin{table}[htb]
\centering
\scriptsize
\caption{Discrimination of the stage-1 audio probability on all test cycles versus the restricted pediatric subset (Meditron recordings of patients aged 12 or younger; 333 cycles, 14 healthy and 7 unhealthy patients).}
\label{tab:ctrl_auc}
\begin{tabular}{l p{2.5cm} p{2.5cm} p{2.5cm}}
\toprule
\textbf{Stage-1 model} & \textbf{AUC, all test cycles} & \textbf{AUC, restricted subset (cycle)} & \textbf{AUC, restricted subset (patient mean)} \\
\midrule
CNN-LSTM (proposed) & 0.881 & 0.531 & 0.469 \\
CNN only & 0.885 & 0.449 & 0.418 \\
LSTM only & 0.903 & 0.518 & 0.408 \\
\bottomrule
\end{tabular}

\end{table}

\subsubsection{Architectural Ablation of the Acoustic Module}
\label{sec:arch}

Table~\ref{tab:arch_ablation} compares the proposed CNN-LSTM with a CNN-only and an LSTM-only acoustic module under the same protocol. The CNN-LSTM (154,914 parameters) has lower balanced-accuracy point estimates than its components: at threshold 0.5 the CNN-only (21,282 parameters) and LSTM-only (35,426 parameters) modules reach 79.73\% and 81.44\% BA, against 67.60\% for the CNN-LSTM, with overlapping uncertainty and similar AUCs (0.885, 0.903 and 0.881). After fusion with the metadata all three give the same 96.92\%.

\begin{table*}[htb]

\centering
\scriptsize
\caption{Architectural ablation of the acoustic module (audio-only, threshold 0.5, patient-disjoint test partition) and the final fused BA.}
\label{tab:arch_ablation}
\resizebox{\textwidth}{!}{
\begin{tabular}{lcccccccc}
\toprule
\textbf{Stage-1 model} & \textbf{Params} & \textbf{OOF AUC} & \textbf{Se} & \textbf{Sp} & \textbf{BA} & \textbf{95\% CI} & \textbf{AUC} & \textbf{$F_2$+AdaBoost BA} \\
\midrule
CNN-LSTM (proposed) & 154,914  & 0.714 & 92.91 & 42.29 & 67.60 & 57.1--77.4 & 0.881 & 96.92 \\
CNN only & 21,282 & 0.706 & 80.61 & 78.86 & 79.73 & 71.4--86.0 & 0.885 & 96.92 \\
LSTM only & 35,426 & 0.672 & 85.16 & 77.71 & 81.44 & 72.9--88.6 & 0.903 & 96.92 \\
\bottomrule
\end{tabular}
}
\end{table*}

\subsubsection{Leave-One-Device-Out Evaluation}
\label{sec:lodo}

Healthy recordings exist only for Meditron, so specificity cannot be estimated on any held-out device, and Meditron itself cannot be held out. We therefore trained the audio model on all patients that have no recording on the held-out device and measured the sensitivity on that device (Table~\ref{tab:lodo}). The sensitivity falls from 98.7\% (in-distribution) to 46.9\% (95\% CI 40.6--53.3) for AKGC417L, from 76.1\% to 50.6\% for Litt3200 and from 82.2\% to 50.5\% for LittC2SE. Specificity cannot be estimated because these held-out devices contain no healthy patients. Part of this drop is explained by the removal of the held-out device's patients (for instance most adults with COPD) from the training data, but the result shows reduced sensitivity under this combined device and patient-distribution shift, so the small change from $F_1$ to $F_2$ cannot be taken as evidence of device independence.

\begin{table}[htb]

\centering
\scriptsize
\caption{Leave-one-device-out sensitivity of the audio model (threshold 0.5). All cycles of these devices are from diseased patients; specificity cannot be estimated because healthy recordings exist only for Meditron.}
\label{tab:lodo}
\begin{tabular}{p{1.5cm}cccp{1.5cm}c}
\toprule
\textbf{Held-out device} & \textbf{Patients} & \textbf{Cycles} & \textbf{Se, held-out (95\% CI)} & \textbf{Se, in-distribution} & \textbf{$\Delta$} \\
\midrule
AKGC417L & 32 & 4346 & 46.9 (40.6--53.3) & 98.7 & -51.8 \\
Litt3200 & 11 & 502 & 50.6 (35.7--69.5) & 76.1 & -25.5 \\
LittC2SE & 23 & 594 & 50.5 (30.2--64.3) & 82.2 & -31.6 \\
\bottomrule
\end{tabular}
\end{table}

\section{Discussions and Comparative Analysis}
\label{sec:final_results}
The proposed framework first classifies lung sound segments using a CNN-LSTM model trained on 4.59-second log-Mel spectrograms. The model was trained with early stopping using the Hybrid Sampling dataset and achieved a baseline acoustic performance (out-of-fold protocol) with a sensitivity of 92.91\% and specificity of 42.29\% on the patient-disjoint test partition. The continuous predicted probabilities from the CNN-LSTM model were subsequently fused with demographic and technical metadata and evaluated using multiple ML classifiers, where AdaBoost provided a final binary balanced accuracy of 96.92\%, identical to metadata-only models and to a one-line age rule.

Adding acoustic probabilities did not increase the reported test binary balanced accuracy above the metadata-only baseline. This finding applies to the evaluated models, threshold and partition; it does not establish that the audio contains no additional information. Recording equipment is itself strongly correlated with the label in ICBHI (Section~\ref{sec:label_confound}), a device-only model reaches 93.79\%, and the held-out-device experiment (Table~\ref{tab:lodo}) shows that the audio model's sensitivity falls to 47--51\% on stethoscopes that were not used for training. The small change from $F_1$ to $F_2$ therefore cannot be used as evidence of device independence.

\clearpage
\begin{sidewaystable}[p]
\centering
\footnotesize
\caption{Reported ICBHI results and evaluation protocols for prior studies, alongside the ConvSeqBoost framework and its baselines. Sound-event classification (Part A) predicts normal versus adventitious cycles; diagnosis-label classification (Parts B and C) predicts healthy versus diseased subjects from recordings or cycles. These are different endpoints, and the partitions and evaluation units also differ. ICBHI scores are retained for the sound-event studies; BA denotes binary balanced accuracy for diagnosis-label prediction. The table provides context, not a cross-task performance ranking.}
\label{tab:final_comparison}
\setlength{\tabcolsep}{4pt}
\renewcommand{\arraystretch}{1.13}
\begin{adjustbox}{max width=\textheight}
\begin{tabular}{lllrrrrl}
\toprule
\textbf{Split / protocol} & \textbf{Method / model} & \textbf{Ref.} & \textbf{Sp (\%)} & \textbf{Se (\%)} & \textbf{Score (\%)} & \textbf{Uncertainty} & \textbf{Endpoint / unit} \\
\midrule
\multicolumn{8}{l}{\textbf{A. Prior studies: sound-event classification (ICBHI score)}} \\
\midrule
\multirow{7}{*}{Official 60:40}
& ResNet50, DA, SC, vanilla fine-tuning & \cite{Nguyen2022} & 76.33 & 52.12 & 64.22 & -- & 2-class sound / cycle \\
& ResNet50, StochNorm & \cite{Nguyen2022} & 78.86 & 49.79 & 64.32 & -- & 2-class sound / cycle \\
& ResNet50, CoTuning & \cite{Nguyen2022} & 79.34 & 50.14 & 64.74 & -- & 2-class sound / cycle \\
& ResNet101, CoTuning, StochNorm & \cite{Nguyen2022} & 78.56 & 48.67 & 63.61 & -- & 2-class sound / cycle \\
& PatchMix CL & \cite{Bae2024} & 81.66 & 55.77 & 68.71 & $\pm$0.59 & 2-class sound / cycle \\
& CycleGuardian & \cite{Chu2025} & 73.19 & 59.57 & 66.38 & -- & 2-class sound / cycle \\
& CycleGuardian (Soft Cosine) & \cite{Chu2025} & 71.93 & 62.77 & 67.35 & -- & 2-class sound / cycle \\
\midrule
\multirow{3}{*}{5-fold CV}
& CNN-MoE & \cite{Pham2021} & 86.60 & 82.60 & 84.40 & -- & 2-class sound / cycle \\
& C-RNN & \cite{Pham2020} & 86.00 & 83.00 & 85.00 & -- & 2-class sound / cycle \\
& Ensemble of CNN-MoE and C-RNN & \cite{Pham2020} & 86.00 & 85.00 & 86.00 & -- & 2-class sound / cycle \\
\midrule
\multicolumn{8}{l}{\textbf{B. Prior studies: binary diagnosis labels (BA)}} \\
\midrule
Official 60:40 & Boosted tree + patient-level aggregation & \cite{Chambres2018} & 84.62 & 85.29 & 84.95$^{a}$ & -- & Diagnosis / patient \\
Official 60:40 & CNN-MoE (Task 2-2) & \cite{Pham2021} & 71.00 & 98.20 & 84.10 & -- & Diagnosis / recording \\
5-fold random CV & CNN-MoE (Task 2-2) & \cite{Pham2021} & 86.70 & 97.90 & 92.00 & -- & Diagnosis / recording \\
\midrule
\multicolumn{8}{l}{\textbf{C. This study: ConvSeqBoost and baselines (BA)}} \\
\midrule
5-fold grouped CV (train) & ConvSeqBoost ($F_2$, 20 est.) & -- & 81.00 & 93.10 & 87.00 & -- & Diagnosis / cycle \\
\midrule
\multirow{6}{*}{\shortstack[l]{Modified patient-\\disjoint test}}
& ConvSeqBoost ($F_1$) & -- & 100.00 & 93.85 & 96.92 & 93.8--99.1 & Diagnosis / cycle \\
& ConvSeqBoost ($F_2$) & -- & 100.00 & 93.85 & 96.92 & 93.8--99.1 & Diagnosis / cycle \\
& ConvSeqBoost ($F_2$) & -- & 100.00 & 79.41 & 89.71 & -- & Diagnosis / patient \\
& Audio only (stage 1 + LogReg) & -- & 77.14 & 80.61 & 78.88 & 67.3--87.8 & Diagnosis / cycle \\
& Metadata only (AdaBoost) & -- & 100.00 & 93.85 & 96.92 & 93.8--99.1 & Diagnosis / cycle \\
& Age rule ($\mathrm{age}\leq12 \rightarrow$ healthy) & -- & 100.00 & 93.85 & 96.92 & 93.3--99.0 & Diagnosis / cycle \\
\bottomrule
\end{tabular}
\end{adjustbox}
\par\smallskip
\begin{minipage}{0.98\textheight}
\footnotesize
Sp = specificity; Se = sensitivity; BA = binary balanced accuracy; DA = data augmentation; SC = spectrum correction. Uncertainty for PatchMix CL is the reported $\pm$ value; ranges for this study are patient-clustered 95\% confidence intervals. The grouped CV row is an internal selection result, not an independent test estimate (the acoustic stage is not fully nested). $^{a}$Calculated from the published patient confusion matrix (29/34 diseased and 11/13 healthy correctly classified). Dashes indicate values not shown here.
\end{minipage}
\end{sidewaystable}
\clearpage

Numerous studies have implemented various train-test split protocol which they use to evaluate their work beyond the established 60:40 train-test split (Table~\ref{tab:final_comparison}).
Studies by \cite{Gairola2021}, \cite{Kok2019}, \cite{Perna2019}, and \cite{Nguyen2020} adopted the 80:20 split for training and evaluation. Several studies also used cross-validation (CV) protocols that included 5-fold CV~\cite{Pham2021, Pham2020, Mukherjee2021} and stratified 10-fold CV \cite{Brunese2022} for training and testing. The performance metrics reported in the literature summarized in Table~\ref{tab:final_comparison} are not directly comparable with ours. The sound-event rows concern normal versus adventitious cycles, whereas our task is the binary classification of patients as healthy or diseased from their cycles (Section~\ref{sec:label_confound}). The diagnosis-label rows provide closer endpoint context, but differ in partition and evaluation unit. ConvSeqBoost reaches 96.92\% pooled-cycle BA and 89.71\% patient-level BA on the modified patient-disjoint test partition; its pooled-cycle BA exceeds the audio-only logistic-regression baseline (78.88\%) but is matched by metadata-only AdaBoost and the age rule. These results describe the evaluated framework and the contribution of its inputs; they do not establish state-of-the-art performance across different tasks or protocols.

In addition to protocol comparison, analyzing the trade-off between sensitivity and specificity offers a more clinically meaningful interpretation of model performance. The sensitivity--specificity balance of the full model (sensitivity 93.85\%, specificity 100\%) hides a systematic failure: all patients younger than five with URTI or bronchiolitis are classified as healthy (Section~\ref{sub:failure_analysis}), and the patient-level binary balanced accuracy is 89.71\%. The nuances of this trade-off are further illustrated in Subsection~\ref{sub:6.3}.

The framework uses a fixed patient-disjoint partition with cross-validated model selection on the training patients; the reported evaluation uses out-of-fold acoustic training and subsequent meta-classifier training, but the fixed partition contains only 48 test patients (14 healthy), so all test-set estimates have wide uncertainty, and repeated patient-level splits or external datasets would be required to establish generalization.

Furthermore, the results show that demographic metadata features which include age explain the performance on this dataset. Age and recording device largely determine the label in ICBHI, so the metadata effects reported here are properties of the dataset's sampling and should not be interpreted as a clinically valid diagnostic signal. The acoustic module shows limited observed discrimination within the single-device pediatric subset (Section~\ref{sec:ctrl}), so the claim that fusing lung sounds with metadata enables context-based prediction of overlapping conditions such as asthma and COPD is not supported by our evidence.

Evaluated under a patient-disjoint evaluation protocol, ConvSeqBoost serves as a compact baseline. Further evaluation on balanced, multi-device and age-matched cohorts is needed before clinical or real-time edge deployment can be assessed.

\subsection{Ensemble Learning Classification Model}
The proposed ensemble structure includes two stacked layers. The first level combines the CNN-LSTM module, which functions as an automated feature extractor, converting complicated log-Mel spectrograms into a single acoustic probability—the first prediction. The second level employs Adaboost, an ensemble ML algorithm, to classify respiratory abnormality status across recorded cases (e.g., COPD, Asthma, URTI, and LRTI) using learned acoustic representations, physiological demographics, and technical metadata features.

\subsection{Computational Characteristics}
The following parameter and storage counts distinguish one acoustic model from the five-model inference ensemble.
The complexity of the first stage, inference using the CNN-LSTM model, is linear at $O(T)$, where $T$ is the temporal length of the input spectrogram. This simplification is standard in asymptotic analysis, as the complex operations within the convolutional and recurrent layers are a fixed cost per time step for a trained model. More granular formalisms show the total complexity as the sum of per-time-step operations multiplied by the sequence length, confirming that the model's runtime scales linearly with audio duration~\cite{TSIRONI201776}.

The second stage employs an AdaBoost classifier; while its offline training complexity is $O(T' \cdot M \cdot N \log N)$ (dependent on estimators $T'$, features $M$, and samples $N$), the critical online prediction phase is highly efficient at just $O(T')$~\cite{FREUND1997119}.
Since $T$ is the variable that actually scales with the input size, it dominates the complexity. The $O(T')$ part is a small, constant amount of work added on top. Therefore, the combined complexity of the fused models simplifies to just $O(T)$ for one acoustic model. Averaging $K=5$ acoustic models requires $O(KT)$ acoustic inference work, which remains $O(T)$ for fixed $K$.

The final CNN-LSTM module consists of 154,914 trainable parameters. At 32-bit floating-point (FP32) precision (4 bytes per parameter), one acoustic model requires \textbf{0.62 MB (0.59 MiB)} of weight storage. The five-model inference ensemble requires $5 \times 154{,}914 \times 4 = 3{,}098{,}280$ bytes, approximately \textbf{3.10 MB (2.95 MiB)}, for acoustic weights alone. These counts exclude the meta-classifier, activations, buffers and runtime overhead. Runtime RAM usage and latency profiling on embedded hardware have not yet been performed and remain future work.

{\color{black}
\subsection{CNN-LSTM Architectural Ablation}
\label{sec:lstm_ablation}
}

\begin{figure}[ht]
    \centering
    {\includegraphics[width=0.7\linewidth]{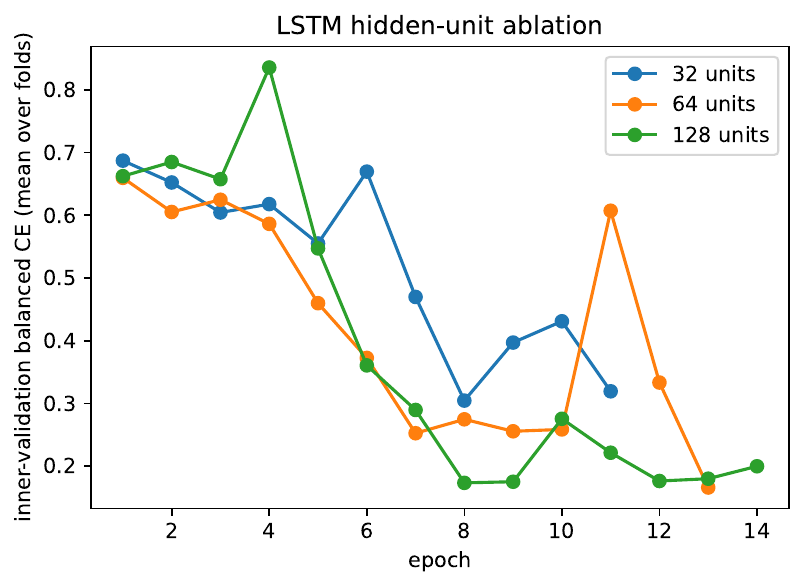}}
    \caption{Mean inner-validation (class-balanced) cross-entropy per epoch over the five folds for 32, 64 and 128 LSTM hidden units.}
    \label{fig:lstm_ablation}
\end{figure}

An ablation analysis was carried out on the LSTM hidden unit dimensions, re-computed under the out-of-fold protocol with identical settings (32, 64 and 128 hidden units; Table~\ref{tab:lstm_hidden}, Figure~\ref{fig:lstm_ablation}). The mean inner-validation loss decreases with size (0.444, 0.365 and 0.330 for 32, 64 and 128 units), but the fold-to-fold standard deviation (0.21--0.28) is larger than the differences between sizes, the out-of-fold AUC is 0.72, 0.71 and 0.79, the audio-only test binary balanced-accuracy scores are 74.52\%, 67.60\% and 71.49\%, and the fused $F_1$ and $F_2$ test scores are identical (96.92\%) for all sizes. These results do not establish a clear advantage of one hidden size. We keep 64 units (154,914 parameters) because it is compact and gives the same reported fused score; 128 units has the lowest mean validation loss but 2.2 times more parameters.

\begin{table*}[htb]

\centering
\scriptsize
\caption{LSTM hidden-unit ablation under the out-of-fold protocol (hybrid sampling).}
\label{tab:lstm_hidden}
\resizebox{\textwidth}{!}{
\begin{tabular}{lcccccccc}
\toprule
\textbf{Hidden units} & \textbf{Params} & \textbf{Inner-val. loss (mean $\pm$ SD)} & \textbf{Epochs} & \textbf{OOF AUC} & \textbf{Stage-1 BA} & \textbf{Stage-1 AUC} & \textbf{$F_1$ BA} & \textbf{$F_2$ BA} \\
\midrule
 32 & 75,250 & 0.444 $\pm$ 0.213 & 8.2 & 0.722 & 74.52 & 0.877 & 96.92 & 96.92 \\
64 & 154,914  & 0.365 $\pm$ 0.251 & 8.0 & 0.714 & 67.60 & 0.881 & 96.92 & 96.92 \\
128 & 341,890 & 0.330 $\pm$ 0.276 & 9.2 & 0.792 & 71.49 & 0.883 & 96.92 & 96.92 \\
\bottomrule
\end{tabular}
}
\end{table*}

\subsection{AdaBoost Hyperparameter Sensitivity Ablation}
\label{sub:6.3}
\begin{figure}[htb]
    \centering
    {\includegraphics[width=\textwidth]{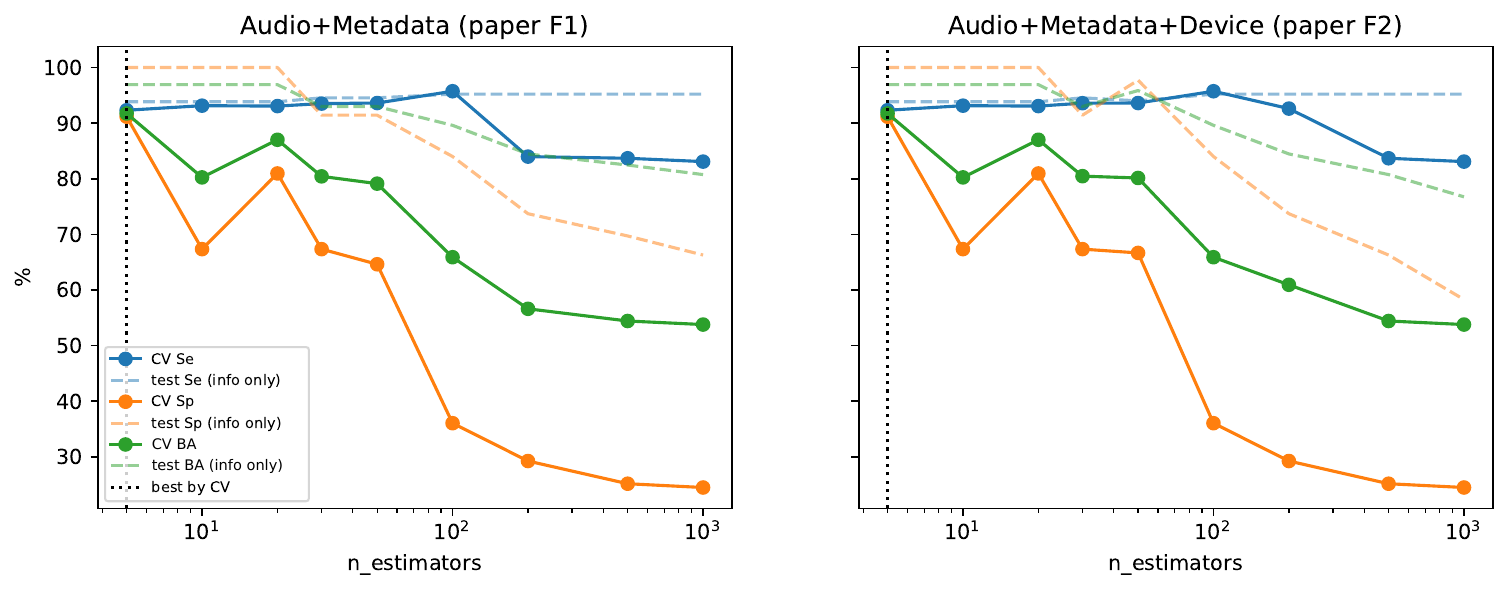}}
    \caption{Sensitivity analysis of the AdaBoost module across Feature Set 1 (left) and Feature Set 2 (right) for 5 to 1000 estimators (log scale). Solid: cross-validation on training patients (selection criterion); dashed: test partition (information only); the dotted line marks the estimator count with the best cross-validation score.}
    \vspace{2pt}
    \label{fig:adaboost_sensitivity}
\end{figure}

As established in sub-subsection~\ref{sub:3.3.3}, the ICBHI dataset exhibits a significant class imbalance, with unhealthy samples outnumbering healthy ones by a factor of about 27 in the training set. We performed a sensitivity analysis on the AdaBoost module, varying the number of estimators from 5 to 1000 (Figure~\ref{fig:adaboost_sensitivity}, Table~\ref{tab:ada_sens}). The solid curves are the patient-grouped cross-validation scores on the training patients, which form the selection criterion; the dashed curves show the test partition for transparency and are not used for any choice.

\begin{itemize}
    \item \textbf{Selected Complexity:} The cross-validation score is highest for very few estimators (CV BA 91.7\% with 5 estimators, 80.2\% with 10, 87.0\% with 20 and 53.8\% with 1000 for $F_2$). The main pipeline searched $\{10,20,50,100,200\}$ and selected 20 estimators; the test binary balanced accuracy is 96.9\% for both 5 and 20 estimators, so this choice does not affect the reported results.
    \item \textbf{Complexity and Class Bias (High Estimators):} Beyond about 30 estimators the test binary balanced accuracy decreases (from 96.9\% to 76.8\% for $F_2$ at 1000 estimators) because specificity falls (to 58\%), and the cross-validation score falls to 53.8\%: the ensemble starts to fit the many adult/diseased cycles and loses the healthy class. The 100\% specificity at low estimator counts matches the age-rule result and does not establish generalization.
\end{itemize}

\begin{table}[htb]

\centering
\scriptsize
\caption{AdaBoost estimator sensitivity for Feature Set 2. Selection uses the cross-validation columns only ($^\star$: best CV score); test columns are shown for transparency.}
\label{tab:ada_sens}
\begin{tabular}{lcccccc}
\toprule
\textbf{Estimators} & \textbf{CV Se} & \textbf{CV Sp} & \textbf{CV BA} & \textbf{Test Se} & \textbf{Test Sp} & \textbf{Test BA} \\
\midrule
5 & 92.3 & 91.2 & 91.7$^\star$ & 93.8 & 100.0 & 96.9 \\
10 & 93.1 & 67.3 & 80.2 & 93.8 & 100.0 & 96.9 \\
20 & 93.1 & 81.0 & 87.0 & 93.8 & 100.0 & 96.9 \\
30 & 93.6 & 67.3 & 80.5 & 94.5 & 91.4 & 93.0 \\
50 & 93.6 & 66.7 & 80.1 & 94.0 & 97.7 & 95.9 \\
100 & 95.7 & 36.0 & 65.9 & 95.2 & 84.0 & 89.6 \\
200 & 92.6 & 29.2 & 60.9 & 95.2 & 73.7 & 84.5 \\
500 & 83.7 & 25.2 & 54.4 & 95.2 & 66.3 & 80.8 \\
1000 & 83.1 & 24.5 & 53.8 & 95.2 & 58.3 & 76.8 \\
\bottomrule
\end{tabular}
\end{table}

{\color{black}

\subsection{Failure Case Analysis and Limitations of ConvSeqBoost}
\label{sub:failure_analysis}
}

A failure case analysis was carried out on the test partition predictions of the full-input AdaBoost (Table~\ref{tab:error_analysis}). All 158 false negatives occur in Meditron recordings of children younger than five: 72 URTI cycles across 4 patients and 86 bronchiolitis cycles across 3 patients. No errors occur among the 2,396 COPD cycles or the 175 healthy cycles in the test split. Because all test healthy cycles come from young Meditron recordings and diseased cycles are heavily skewed toward COPD, these error patterns reflect the demographic and device distribution of the ICBHI test cohort and motivate balanced, multi-device pediatric datasets in future work. The pneumonia patient (ID 226) and LittC2SE recordings were assigned to the training partition and are therefore absent from the test split.

\begin{table}[htb]

\centering
\scriptsize
\caption{Detailed failure case analysis (test partition, $N=2{,}743$ cycles, 48 patients) of the full-input AdaBoost. All errors are in patients younger than five with URTI or bronchiolitis recorded with the Meditron stethoscope; every healthy cycle is classified correctly and no adult cycle is misclassified. Equipment counts are nonexclusive: a patient recorded with several devices is counted for each device.}
\label{tab:error_analysis}
\begin{tabular}{llp{1cm}p{1.2cm}p{1cm}p{1cm}p{1cm}}
\toprule
\textbf{Category} & \textbf{Subgroup} & \textbf{Total Samples} & \textbf{Patients} & \textbf{False Negatives} & \textbf{False Positives} & \textbf{Patients with errors} \\
\midrule
Age Group & child & 30 & 3 & 0 & 0 & 0 \\
 & age $\leq 5$ & 303 & 18 & 158 & 0 & 7 \\
 & middle-aged & 514 & 6 & 0 & 0 & 0 \\
 & senior & 1896 & 21 & 0 & 0 & 0 \\
\midrule
Pathology & Bronchiectasis & 14 & 1 & 0 & 0 & 0 \\
 & Bronchiolitis & 86 & 3 & 86 & 0 & 3 \\
 & COPD & 2396 & 26 & 0 & 0 & 0 \\
 & Healthy & 175 & 14 & 0 & 0 & 0 \\
 & URTI & 72 & 4 & 72 & 0 & 4 \\
\midrule
Equipment & AKGC417L & 1775 & 15 & 0 & 0 & 0 \\
 & Litt3200 & 474 & 10 & 0 & 0 & 0 \\
 & Meditron & 494 & 24 & 158 & 0 & 7 \\
\bottomrule
\end{tabular}
\end{table}

\section{Conclusions and Future Directions}
\label{sec:conclusion}

In this study we audited ConvSeqBoost, a two-stage multimodal framework that stacks the probabilities of a compact CNN-LSTM acoustic module (154,914 parameters) with patient metadata in an AdaBoost meta-classifier, and we evaluated it under a patient-disjoint evaluation protocol with out-of-fold stacking, cross-validated model selection and patient-clustered confidence intervals. The full model reaches a binary balanced accuracy of 96.92\% (95\% CI 93.8--99.1), but the same score is obtained by metadata-only models and by a one-line age rule, and adding acoustic probabilities does not improve the reported balanced accuracy. Within the restricted pediatric subset (Meditron recordings of patients aged 12 or younger) the evaluated models show limited observed discrimination, the sensitivity of the audio model on held-out stethoscopes drops to 47--51\%, and at the patient level the full model misses all seven patients younger than five with URTI or bronchiolitis (patient-level BA 89.71\%). These results indicate that the binary ICBHI patient-diagnosis task is dominated by age and device shortcuts, so claims of state-of-the-art performance, hardware immunity, early diagnosis or edge deployment cannot be supported with these data.

\textbf{Limitations.} This evaluation has several limitations: the test cohort is relatively small (48 patients, including 14 healthy patients), and the restricted pediatric subset contains only 21 patients; age, device and diagnosis are strongly confounded in ICBHI; age, sex and BMI imputation used the full patient-level demographic table, and duration selection used the full cycle-duration distribution; stage-2 CV is not fully nested; the evaluation relies on a single dataset and one training-seed schedule without repeated independent runs; stage-1 training shows variability across folds due to early stopping; the rule benchmarks are descriptive and do not provide independent validation; held-out-device tests contain no healthy cases and also change the training-patient distribution; severity and early-detection annotations are unavailable; and embedded-device runtime has not been evaluated. These factors limit the extent to which the results can be generalised to other clinical settings.

Future work should focus on improving the reliability and generalisability of respiratory sound analysis. Attention mechanisms and transformer-based architectures could be explored to identify informative patterns in lung sounds. Further evaluation should use balanced recordings of healthy and diseased patients across the same age groups and stethoscope devices. Repeated patient-disjoint splits and multiple random seeds would help assess the stability of the reported results. In addition, cycle-level classification of adventitious sounds, particularly crackles and wheezes, could provide more specific targets than binary patient-level diagnosis. Device-invariant feature learning and adversarial training could also be investigated to reduce dependence on recording hardware.

Finally, validation on external respiratory datasets and evaluation of fairness across demographic groups will be important for assessing generalisability across clinical settings and populations.

\section*{Statements and Declarations}

\textbf{Conflict of interest}: All authors declare that they have no competing financial interests or personal relationships that could have appeared to influence the work reported in this paper.\\

\noindent\textbf{Data Availability Statement}
 The ICBHI 2017 Respiratory Sound Database used for training and evaluation is available from the
\href{https://bhichallenge.med.auth.gr/ICBHI_2017_Challenge}{official ICBHI Challenge repository}.
\noindent Details of the dataset collection and annotation process are described in
\href{https://doi.org/10.1007/978-981-10-7419-6_6}{Rocha et~al.~(2018)}.
The patient-level partition, result tables, logs and analysis notebooks are available from the corresponding author upon reasonable request.

\bibliographystyle{unsrt}
\bibliography{export}
\end{document}